\documentclass[10pt,twocolumn,letterpaper]{article}
\usepackage[pagenumbers]{cvpr}
\usepackage{multirow}

\usepackage{colortbl}
\definecolor{improvegray}{gray}{0.82}
\usepackage{algorithm}
\usepackage[noend]{algpseudocode}
\newcommand{\Gen}[1]{{\color{orange!85!black}[#1]}}

\definecolor{cvprblue}{rgb}{0.21,0.49,0.74}
\usepackage[breaklinks,colorlinks,allcolors=cvprblue]{hyperref}
\hypersetup{
  pdftitle={CNS-Adapter: Exploring Cross-View Normal Support in Industrial Anomaly Detection},
  pdfauthor={Zhenyu Fan, Yunkang Cao, Xiaokai Bai, Guifang Duan, Zhenyu Liu, Hui-liang Shen, Jianrong Tan}
}

\title{CNS-Adapter: Exploring Cross-View Normal Support \\ in Industrial Anomaly Detection}

\author{%
Zhenyu Fan$^{1}$\thanks{Equal contribution.},
Yunkang Cao$^{3}$\footnotemark[1],
Xiaokai Bai$^{1}$,
Guifang Duan$^{2}$\thanks{Corresponding author.}\\[0.45ex]
Zhenyu Liu$^{2}$,
Hui-liang Shen$^{1}$,
Jianrong Tan$^{2}$\\[1ex]
$^{1}$College of Information Science and Electronic Engineering, Zhejiang University\\
$^{2}$State Key Laboratory of CAD\&CG, Zhejiang University\\
$^{3}$School of Artificial Intelligence and Robotics, Hunan University\\
}

\begin{document}
\maketitle

\begin{abstract}
Industrial anomaly detection (IAD) across viewpoints is restricted by view-induced variance and limited training data. Existing paradigms directly derive and integrate intrinsic normality from multi-view samples, but they rely on specific view configurations or extensive training data. Although reference-based AD methods provide an effective way in data scarcity settings, the variance between query and references from different views constrains their applicability. To address these, we propose a new solution for multi-view normality modeling termed Cross-view Normal Support (CNS), focusing on the reliable cross-view associations between references and the query. Building on CNS, we propose CNS-Adapter, a plug-in method that enhances the reconstruction backbone for cross-view anomaly detection with limited training data. Specifically, we introduce the coupled correspondence and identity anchors to establish and fully exploit CNS as the reconstruction guidance. The proposed dual-source anomaly scoring additionally extends CNS to final discrepancy comparison. All these CNS-based  components complementarily contribute to the new state-of-the-art performance on four benchmarks and six backbones, demonstrating the effectiveness and versatility of our CNS-Adapter. Code will be available soon.
\end{abstract}

\vspace{-4mm}
\section{Introduction}
\label{sec:intro}

Industrial anomaly detection (IAD)~\cite{mvtec,uniad,dinomaly,raid} across multiple viewpoints is attracting increasing attention, as a single image reveals only part of the surfaces and structures of multi-faced industrial products. However, these visual observations vary in appearance, occlusion, and illumination, so normal patterns derived in one view may not fit for others. The fundamental challenge therefore arises to establish the cross-view shared normality under view variance.

\begin{figure}[t]
  \centering
  \includegraphics[width=\linewidth]{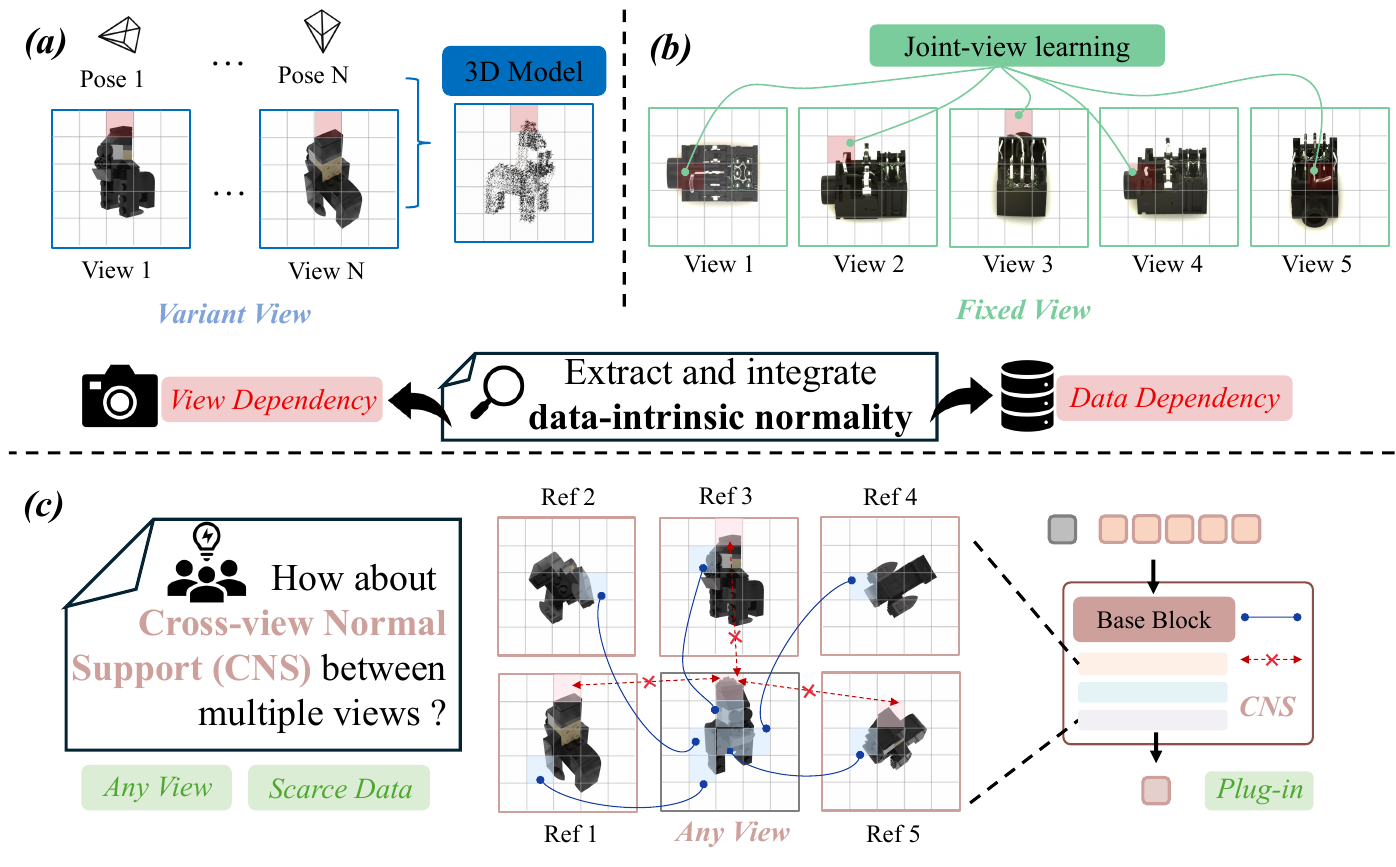}
    \captionsetup{skip=3pt}\caption{{\textbf{Comparison of different AD paradigms across views.} Existing paradigms are constrained by view dependency and data dependency. (a) Pose-agnostic AD relies on explicit camera parameters while (b) multi-view AD is based on fixed view configurations. Both of them require abundant training data for modeling normality. (c) We explore the effect of Cross-view Normal Support (CNS) within reference evidence, achieving generality and reliability across view settings.}}
    \label{fig:comparison}
\vspace{-5mm}
\end{figure}

As illustrated in Fig.~\ref{fig:comparison}(a) and (b), existing IAD methods under generalized multi-view settings follow two main paradigms. Multi-view AD~\cite{immoe,cvdl,mvag-fl} processes a fixed set of inspection views to learn view-specific representations and joint-view dependencies. This ties normality modeling to a prescribed view configuration and restricts the generalization. Representative pose-agnostic AD methods~\cite{rpe-pad,igspad,splatpose+} instead construct an explicit 3D representation of the normal object and render a counterpart in the estimated query pose. However, they rely on explicit geometric parameters for training. Both paradigms are further constrained by limited training data due to the sparse coverage of normal appearance and structure. These limitations stem from the commonality of their mechanisms, which extract intrinsic normality from training observations across views while integrating it by view-dependent design. This essentially leads to inherent data dependency on the coverage of training observations and view dependency on the specific configurations or explicit geometry.

These dependencies motivate us to reconsider how available observations across views contribute to normality modeling. We draw inspiration from recent reference-based AD methods, which utilize a few reference images as explicit normal evidence to assess anomaly deviations~\cite{ideal,flownomaly,fastref}. In multi-view inspection, however, the view-induced variation between references and queries hinders the match for comparable normal content. PADFormer~\cite{padformer} advances this direction through cross-view masked reconstruction, which connects references with queries based on affine alignment and patch similarity. But it still requires abundant training data and repeated reconstruction with random masks.

Despite the above limitations, such reference-guided reconstruction strategy provides a way to adaptively organize normal evidence into the query under cross-view variance. The successive reconstruction stages can also serve as a natural interface for reference guidance. As illustrated in Fig.~\ref{fig:comparison}(c), within this framework, we shift the focus from fixed references or intrinsic normality within training data to reliable cross-view associations between references and query. Our key insight is that shared normality can be directly inferred through the corresponding normal evidence across a few reference views along with the query itself. We formulate such correspondences, supported normal content and their reliability as \textbf{Cross-view Normal Support (CNS)}. It reduces reliance on specific view configurations and extensive training data, while providing more relevant normal evidence than direct references.

Building on CNS, we propose \textbf{CNS-Adapter}, an effective and versatile plug-in adapter that enhances reconstruction backbones for cross-view anomaly detection with limited training data. The CNS is established and applied through two coupled attention anchors within intermediate reconstruction layers, while also extended to the final anomaly assessment through a dual-source scoring head. Specifically, the correspondence anchor learns to establish reliable associations between query and references, directly retrieving relevant normal evidence to guide the reconstruction without abundant training data or particular view settings. The identity anchor converts the above matching agreement into normal support weights, which selectively preserves query-specific normal details for precise reconstruction. Dual-source anomaly scoring head additionally compares the query with matched references in addition to the reconstructed counterpart to reduce spurious detection response. Experiments across four benchmarks and six backbones demonstrate the effectiveness of CNS-Adapter in both multi-view AD and pose-agnostic AD settings with limited training data. A series of ablation studies further reveal that CNS derived from five uniform reference views can already provide effective normal evidence. Our main contributions are as follows:

\begin{itemize}
    \item We reformulate multi-view normality modeling through Cross-view Normal Support (CNS) and propose CNS-Adapter, an effective and versatile plug-in method for cross-view anomaly detection under limited training data.
    \item We propose coupled attention anchors to establish and apply the CNS as the reconstruction guidance, reducing the reliance on training data as well as view configurations.
    \item We introduce dual-source anomaly scoring to further extend CNS into the discrepancy comparison, which complementarily alleviates the false detection response.
    \item We conduct extensive experiments with diverse backbones across different viewing settings, demonstrating the effectiveness and versatility of CNS-Adapter.
\end{itemize}

\section{Related Work}
\label{sec:related}

\begin{figure*}[t]
  \centering
  \includegraphics[width=\linewidth]{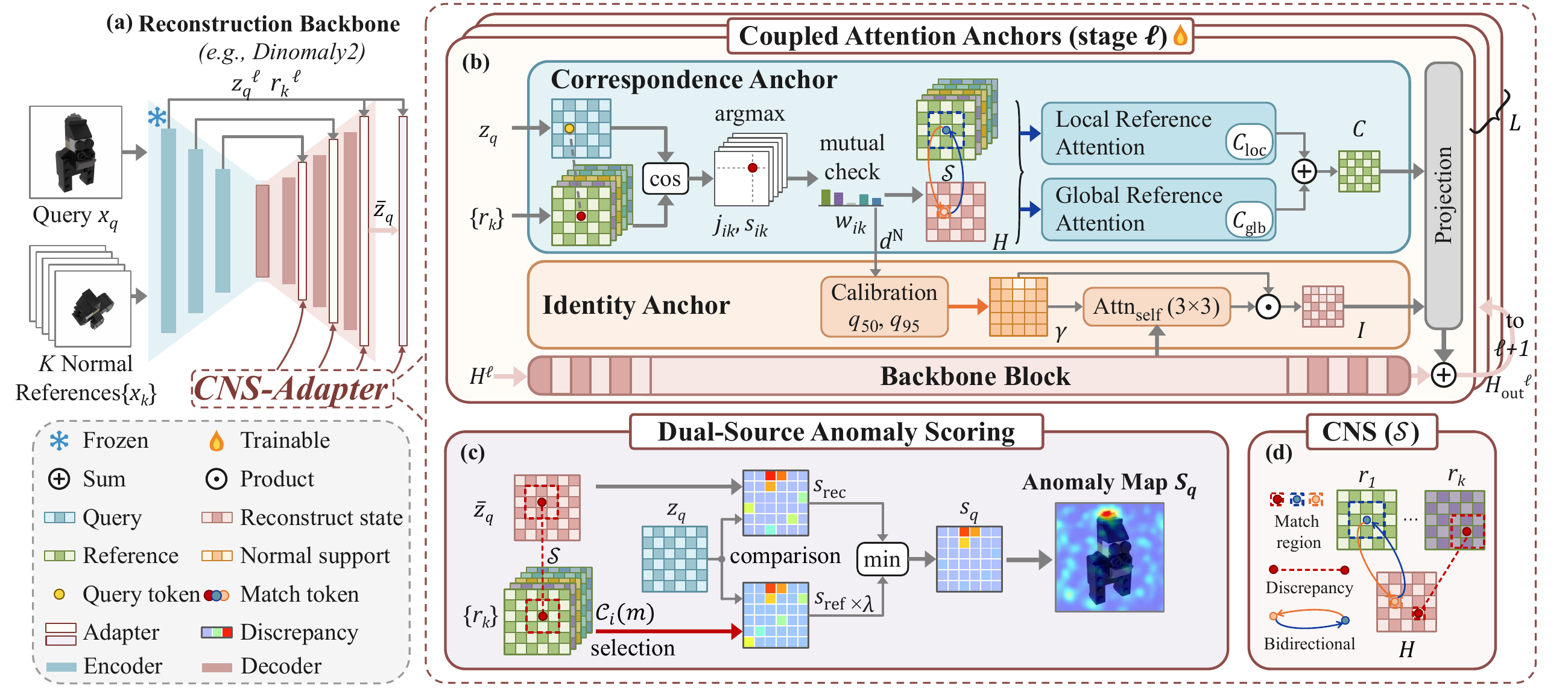}
  \captionsetup{skip=3pt}\caption{\textbf{Overview of CNS-Adapter.} (a) Each query is reconstructed with $K$ cross-view normal references, the frozen encoder extracts their multi-scale features and integrates them to corresponding decoder stages. (b) The coupled attention anchors exploit the bidirectional CNS guidance: correspondence anchor retrieves normal reference evidence from both local details and global context, while the identity anchor selectively retains the self-normality within the query under correspondence guidance. (c) Dual-source anomaly scoring further complements the reconstructed discrepancy with another CNS-selected reference evidence. (d) Illustration of our proposed CNS guidance.}
  \label{fig:pipeline}
\vspace{-5mm}
\end{figure*}

\subsection{Anomaly Detection Across Viewpoints}

\textbf{Multi-view AD} exploits complementary observations from a prescribed set of inspection views. Attention-based methods~\cite{mvad,cvdl,mvag-fl} aggregate view-specific features through learned cross-view dependencies, while geometry-aware approaches~\cite{idif,vsad} establish associations through voxel fusion or homography alignment. IMMoE~\cite{immoe} addresses incomplete observations, and MATCH~\cite{match} adopts flow matching to model view-conditioned normal distributions. These mechanisms improve joint-view modeling, but their learned relationships remain associated with the training view configuration and are unsuitable to generalize.

\textbf{Pose-agnostic AD} targets queries from arbitrary, unknown viewpoints. Representative methods establish the explicit 3D representation to render a normal counterpart at the estimated query pose. They start with the NeRF-based OmniposeAD~\cite{pad,nerf} and subsequently adopt Gaussian representations~\cite{splatpose,igspad,splatpose+}, while some works also improved pose estimation mechanism~\cite{rpe-pad}. PIAD~\cite{piad} and Wave-Pose3D~\cite{wavelet} further address illumination. However, these 3D-based approaches require precise camera parameters for reconstruction and query pose registration. PADFormer~\cite{padformer} instead uses affine feature alignment and patch selection to guide the masked reconstruction with normal references, firstly removing geometric reliance. But it often fails in reconstruction quality under random masks.

Moreover, most existing methods are established on abundant training data. In contrast, we propose the cross-view normal support (CNS) to provide a general mechanism for these generalized multi-view AD tasks, alleviating the dependency on data and view configurations.

\subsection{Reference-Based Anomaly Detection}

\textbf{Feature-level reference prototypes} are widely adopted to identify anomalies with limited training data. PatchCore~\cite{patchcore} and WinCLIP+~\cite{winclip} match query patches against normal reference features for direct detection. RegAD~\cite{regad} and MetaUAS~\cite{metauas} reduce geometric mismatch through feature alignment, while IDEAL~\cite{ideal} utilizes both normal and anomalous references. However, cross-view variance in appearance and visibility inevitably complicates the query-reference match for these methods.

\textbf{Reference-guided reconstruction} integrates normal reference evidence to recover the normal counterpart of query. FastRecon~\cite{fastrecon} and FastRef~\cite{fastref} reconstruct with a few normal references through regression. OneNIP~\cite{onenip} incorporates a normal image prompt into a learned reconstruction model, while Flownomaly~\cite{flownomaly} learns a flow-based recovery operator from normal support features. The resulting counterpart enables local anomaly assessment through reconstruction discrepancies. Beyond the cross-view variance, the reconstruction errors within normal regions can additionally affect the detection performance. 

Our CNS-Adapter, in another way, adaptively establishes the reference-query associations across views, fully exploiting the reliable normal evidence throughout the entire reconstruction process.
\vspace{-2mm}

\section{Method}
\label{sec:method}

\subsection{Preliminaries}
\label{sec:preliminaries}

Considering its transferability and flexibility, we adopt the reconstruction-based AD~\cite{produce,prior,correcting,xmatchad} methods for CNS-Adapter, including the vision and generative backbones. Let $x_q$ denote the query image and $y_q$ its reconstruction target, with $y_q=x_q$ for image-level reconstruction or $y_q=\phi(x_q)$ for feature-level reconstruction, where $\phi$ is a visual encoder. Given the reconstructed counterpart $\bar y_q$, anomalies are assessed through discrepancies in a shared comparison space:

\begin{equation}
s_q(u)
=
D\bigl(\psi(y_q)(u),\psi(\bar y_q)(u)\bigr),
\label{eq:prelim_score}
\end{equation}
where $\psi$ maps both representations into the comparison space, $D$ measures their discrepancy, and $u$ indexes a spatial location. We provide a detailed formulation of the reconstruction process and an analysis of different paradigms in Sec.~\ref{sec:more theoretical analysis} of the supplementary material.

\subsection{Overview}
\label{sec:overview}

We describe the overall implementation using Dinomaly2~\cite{dinomaly2} as the example backbone. As shown in Fig.~\ref{fig:pipeline}, our CNS-Adapter is integrated into mid-stages and the end of the decoder. It processes each query $x_q$ separately with $K$-view normal references $\{x_k\}_{k=1}^{K}$ of the same category. The pretrained encoder first extracts multi-level query features $z_q$ and reference features $\{r_k\}_{k=1}^{K}$. At the following reconstruction stage $\ell \in \{1,\ldots,L\}$, the correspondence anchor establishes CNS $\mathcal S$ and retrieves a reference update $C^\ell$, while the identity anchor assigns correspondence-derived support $\gamma^\ell$ to produce a query update $I^\ell$. Both updates are added to the intermediate reconstruct state $H^\ell$ to guide recovery of the normal counterpart $\bar z_q$. A dual-source scoring head $\mathcal D$ then combines reconstruction and CNS-guided reference discrepancies, $s_{\mathrm{rec}}$ and $s_{\mathrm{ref}}$, into the anomaly map $S_q$.

\subsection{Coupled Attention Anchors}
\label{sec:anchors}

Normal reference prototypes may provide incomplete or poorly matched evidence for query from different views. PADFormer~\cite{padformer} addresses this through learned affine alignment. However, it relies on sufficient training data and discards query information with random masking. We reveal that normal evidence can be derived from both references and queries, while transferring the normality focus to their cross associations. The designed coupled correspondence and identity anchors adopt bidirectional CNS guidance to coordinate reference retrieval with selective retention of query information.

At each reconstruction layer, let $H,z_q\in\mathbb R^{N\times d}$ denote the current reconstructed features and corresponding frozen query features, respectively, where $N$ is the number of spatial tokens and $d$ is the channel dimension. Features from $K$ normal reference views are stacked into $R\in\mathbb R^{KN\times d}$. Layer indices $\ell$ are omitted for clarity.

\subsubsection{Correspondence Anchor}
The correspondence anchors adaptively establish the CNS to identify compatible regions, while retrieving the reference evidence through local and global attention under the query-to-ref CNS guidance. Local attention supplies matched details, while global attention provides context beyond the selected neighborhoods.

For each query token, we first locate its most similar token within each reference view:
\begin{equation}
\begin{aligned}
j_{ik}
&=
\arg\max_j\cos(z_i,r_{kj}),
&
s_{ik}
=
\cos(z_i,r_{k j_{ik}}),
\end{aligned}
\label{eq:correspondence}
\end{equation}
where $z_i$ is the frozen query feature $z_q$ at location $i$ and $j_{ik}$ is the location of the token in view $k$ that is most similar to $z_i$. $r_{kj}$ is the feature at location $j$ in reference view $k$, and $s_{ik}$ measures the similarity of the selected pair. 

To filter out associations within anomaly regions that lack circular spatial consistency, we then match each selected reference token back to the query:
\begin{equation}
\begin{aligned}
\tilde i_{ik}
&=
\arg\max_{i'}\cos(r_{k j_{ik}},z_{i'}),
\mathcal K_i
=
\left\{k\mid\tilde i_{ik}\in\mathcal N(i)\right\},
\end{aligned}
\label{eq:mutual_correspondence}
\end{equation}
where $\tilde i_{ik}$ is the reverse-matched query location and $\mathcal N(i)$ is the $3\times3$ neighborhood of the original location $i$. The set $\mathcal K_i$ obtained from mutual check therefore contains reference views with spatially consistent matches for this query token.

The retained matching scores $\tilde s_{ik}$ are normalized across reference views:
\begin{equation}
w_{ik}
=
\operatorname{softmax}_{k\in\mathcal K_i}(\tilde s_{ik}),
\label{eq:matchscores}
\end{equation}
where $\tilde s_{ik}$ is obtained by applying learnable scaling
to $s_{ik}$. Reliability weights $w_{ik}$ of $k$ outside $\mathcal K_i$ are set to zero.

We conceptually denote CNS $\mathcal S$ as correspondences between references and the query, along with their matched normal evidence and reliability:
\begin{equation}
\begin{aligned}
\mathcal S &= (R,z_q,\mathcal A),
&
\mathcal A =
\left\{(\mathcal K_i,w_{ik})\right\}_{i=1,\ldots,N},
\end{aligned}
\label{eq:cns}
\end{equation}
where $\mathcal A$ specifies the refined correspondence with matched regions $\mathcal K_i$, along with their reliability $w_{ik}$, guiding the coupled anchors for normal reconstruction.

\textbf{Local reference attention.}
Each retained match identifies a reference neighborhood from which normal details can be retrieved. The local attention reads are pooled across reference views:
\begin{equation}
 C_{\mathrm{loc},i}
=
\sum_{k=1}^{K}
w_{ik}\,
\operatorname{Attn}_{\mathrm{loc}}
\left(
h_i,\,
R_{k,\mathcal N(j_{ik})}
\right),
\label{eq:local_reference_attention}
\end{equation}
where $\mathcal N(j_{ik})$ is the $3\times3$ neighborhood around the matched reference location, and $R_{k,\mathcal N(j_{ik})}$ contains its reference features. The operator $\operatorname{Attn}_{\mathrm{loc}}$ performs cross-attention from $h_i$ to these features. The per-view outputs are aggregated using $w_{ik}$ and mapped to the backbone feature space, yielding $C_{\mathrm{loc},i}$ that are then stacked into $C_{\mathrm{loc}}$ with the same shape as $H$. This local read retrieves corresponding reference normal details while accommodating small spatial deviations in the matches.

\textbf{Global reference attention.}
Local neighborhoods provide detailed matches but may omit some useful context. The global branch therefore attends to the complete reference set, using correspondence confidence to emphasize relevant regions. We construct an attention bias $B_{i,(k,j)}$ as
\begin{equation}
B_{i,(k,j)}
=
[s_{ik}]_+
\frac{w_{ik}}{\max_{k'}w_{ik'}}
\,
\mathbb I\!\left[j\in\mathcal N(j_{ik})\right],
\label{eq:correspondence_bias}
\end{equation}
where $[\cdot]_+=\max(\cdot,0)$, $\mathbb I[\cdot]$ is the indicator function, and the column index $(k,j)$ identifies location $j$ in reference view $k$. The bias favors matched neighborhoods according to their positive similarity and relative view weight. 

Combining the local $C_{\mathrm{loc}}$ and global reads $C_{\mathrm{glb}}$ gives
\begin{equation}
\begin{aligned}
C &= C_{\mathrm{loc}} + C_{\mathrm{glb}},
&
C_{\mathrm{glb}} = \operatorname{Attn}_{\mathrm{ref}}(H,R;B),
\label{eq:correspondence_anchor}
\end{aligned}
\end{equation}
where $\operatorname{Attn}_{\mathrm{ref}}$ denotes cross-attention from $H$ to all reference features $R$, with $B$ added to the attention logits. The combined update $C$ supplies corresponding normal details together with broader reference context for reconstruction.

\subsubsection{Identity Anchor}
The identity anchor instead focuses on the contrary ref-to-query direction of CNS. It implements selective query preservation under the above query-reference correspondence to regulate self information propagation, retaining supported details while limiting unsupported contributions.

We assign one normal support weight to each query token, forming $\gamma\in[0,1]^{N\times1}$. Considering the variation of matching agreement, we calibrate query-reference distances $d_i^{\mathrm N}$ against their distribution on normal training observations to obtain this $\gamma$:
\begin{equation}
d_i^{\mathrm N}=1-\sum_{k=1}^{K}w_{ik}[s_{ik}]_+,
\;
\gamma_i
=
\exp\left(
-\frac{[d_i^{\mathrm N}-q_{95}]_+}
{q_{95}-q_{50}}
\right).
\label{eq:normal_support}
\end{equation}
Similar to ~\cite{efficientad}, $q_{95}$ and $q_{50}$ are separately the 95th percentile and median of $d_i^{\mathrm N}$ on normal training samples. The support reflects the query–reference similarity in another way, which is further relative to the observed normal variation.

The identity anchor uses these weights to retain local query information, and its update $I$ is added alongside the correspondence update $C$:
\begin{equation}
\begin{aligned}
I&=\gamma\odot\operatorname{Attn}_{\mathrm{self}}(H;\gamma),
&
H_{\mathrm{out}}=H+C+I.
\label{eq:identity_anchor}
\end{aligned}
\end{equation}
Here, $\operatorname{Attn}_{\mathrm{self}}$ reads each token's $3\times3$ neighborhood in $H$ where the source value features are weighted by their corresponding support weights $\gamma$ to suppress unsupported query content. The outer multiplication controls how much information each target token retains. The resulting identity update $I$ has the same shape as $H$, retaining supported local details and attenuating unsupported content within the identity branch.

In general, $C$ supplies observed normal reference content and $I$ retains supported information from the current query representation. Together, their coupling realizes bidirectional CNS guidance within each adapter, where the same matching evidence guides both reference transfer and query preservation. The updated features $H_{\mathrm{out}}$ then enter the next reconstruction layer.

\subsection{Dual-Source Anomaly Scoring}
\label{sec:dsas}

Reconstruction-based detection typically compares each query only with its reconstructed counterpart, in which reconstruction errors in normal regions may be mistaken for genuine anomalies. To address this, we further extend CNS to propose dual-source anomaly scoring, which introduces normal references as a complementary comparison basis, reducing spurious responses and reliance on reconstruction quality. 

We first establish new CNS matches using the reconstructed features at the deepest decoder stage $\ell=1$:
\begin{equation}
j_{ik}
=
\arg\max_j
\cos\left(\bar z_i^{1},r_{kj}^{1}\right).
\label{eq:scoring_correspondence}
\end{equation}
For each query location $i$ and reference view $k$, we compute the displacement $j_{i'k}-i'$ for each neighboring query location $i'\in\mathcal{N}(i)$. Their coordinate-wise median defines a local displacement estimate $\delta_{ik}$. Reference view $k$ is accepted for location $i$ if at least $m$ of the nine original displacements differ from $\delta_{ik}$ by at most one grid cell along each axis. Each accepted view contributes a $3\times3$ reference window centered at $i+\delta_{ik}$. The union of these windows forms the reference candidate set $\mathcal{C}_i(m)$, which is shared across stages.

At each stage, we compare the query features with both their reconstructed counterparts $\bar z_i$ and the reference candidates in $\mathcal C_i(m)$:

\begin{equation}
\begin{aligned}
s_{\mathrm{rec}}(i)
&=
1-\cos(z_i,\bar z_i),\\
s_{\mathrm{ref}}(i)
&=
\min_{(k,j)\in\mathcal C_i(m)}
\left[1-\cos(z_i,r_{kj})\right],
\end{aligned}
\label{eq:dual_sources}
\end{equation}
in which the reconstructed features determine where to compare, while original query features are compared with both normal sources. We fuse these discrepancies as
\begin{equation}
s_q(i)
=
\min\left(
s_{\mathrm{rec}}(i),
\lambda s_{\mathrm{ref}}(i)
\right),
\label{eq:dual_source_fusion}
\end{equation}
where $\lambda$ scales the reference discrepancy. Fused scores are averaged across stages and upsampled to obtain the final anomaly map $S_q$.

The minimum allows either normal source to explain the query, retaining high anomaly scores where both discrepancies remain large. DSAS thereby complements the reconstructed discrepancy with another CNS-selected normal evidence, where normal details recovered imperfectly can still receive a low anomaly score rather than false-positives.

\subsection{Training Scheme}
\label{sec:training scheme}

Despite the plug-in attributes, our proposed CNS-Adapter shifts normality modeling from extracting intrinsic normal patterns toward establishing and applying the proposed CNS. For vision backbones~\cite{rd++,mambaad,inpformer,dinomaly2}, we adopt the synthetic anomaly strategy~\cite{draem} to jointly train the trainable parts of CNS-Adapter and the original backbone. We also follow the two-stage reference training strategy of ~\cite{padformer}. It starts from self-augmented queries to learn the geometric invariance and robust features, laying foundation for adapting to the more complex cross-view references in the second stage. We keep the original resolution, optimizer, loss and evaluation protocol of original base methods. More details are provided in Supplementary Sec.~\ref{sec:more implementation details}.

\section{Experiments}
\label{sec:experiments}

\begin{table*}[t]
\centering
\captionsetup{skip=3pt}
\caption{\textbf{Quantitative results on MAD\_sim}~\cite{pad} \textbf{and PIAD\_synt}~\cite{piad} under 10\% and 20\% sparse-view settings. The best in \textbf{bold} and the second-highest is \underline{underlined}, while \textcolor{purple}{$\uparrow$} indicate gains.}
\label{tab:pad_comparison}

\newcommand{\padgain}[1]{\textsuperscript{\textcolor{purple}{#1\ensuremath{\uparrow}}}}
\setlength{\tabcolsep}{3pt}

\resizebox{\linewidth}{!}{%
\begin{tabular}{l|cccc|cccc|cccc|cccc}
\hline\hline
\multirow{2}{*}{Method}
& \multicolumn{4}{c|}{MAD\_sim (10\%)}
& \multicolumn{4}{c|}{MAD\_sim (20\%)}
& \multicolumn{4}{c|}{PIAD\_synt (10\%)}
& \multicolumn{4}{c}{PIAD\_synt (20\%)} \\
\cline{2-17}
& P-AUC & AUPRO & I-AUC & I-AP
& P-AUC & AUPRO & I-AUC & I-AP
& P-AUC & AUPRO & I-AUC & I-AP
& P-AUC & AUPRO & I-AUC & I-AP \\
\hline
OmniposeAD~\cite{pad}
& 89.1 & -- & 57.0 & --
& 90.2 & -- & 59.7 & --
& 92.6 & -- & 61.9 & --
& 93.8 & -- & 69.7 & -- \\
SplatPose~\cite{splatpose}
& 90.4 & 77.4 & 59.3 & 86.9
& 92.5 & 76.2 & 66.9 & 91.3
& 95.1 & 72.9 & 71.8 & 91.7
& 95.8 & 74.8 & 73.8 & 92.0 \\
PIAD~\cite{piad}
& 91.6 & \underline{82.4} & 64.2 & \underline{92.9}
& 93.0 & \underline{83.6} & 64.5 & \underline{93.0}
& 96.3 & 73.5 & 74.4 & 91.8
& 97.3 & 75.0 & 82.2 & 94.5 \\
DropGaussian~\cite{dropgaussian}
& \underline{93.1} & -- & 62.3 & --
& \underline{93.6} & -- & 67.5 & --
& 95.6 & -- & 70.1 & --
& 97.3 & -- & 77.8 & -- \\
Wave-Pose3D~\cite{wavelet}
& \textbf{94.0} & -- & \underline{64.6} & --
& \textbf{95.1} & -- & \underline{69.1} & --
& 96.3 & -- & 73.2 & --
& \textbf{97.8} & -- & \underline{82.3} & -- \\
\hline
SD2.1~\cite{sd2.1}
& 88.2 & 72.5 & 56.0 & 91.1
& 88.2 & 72.5 & 56.0 & 91.1
& 94.4 & 81.4 & 66.4 & 91.2
& 94.4 & 81.4 & 66.4 & 91.2 \\
+Ours
& 90.3\padgain{2.1} & 77.7\padgain{5.2}
& 60.8\padgain{4.8} & 92.4\padgain{1.3}
& 91.4\padgain{3.2} & 79.5\padgain{7.0}
& 64.5\padgain{8.5} & \underline{93.0}\padgain{1.9}
& \underline{96.7}\padgain{2.3} & 83.0\padgain{1.6}
& \underline{78.1}\padgain{11.7} & \underline{94.4}\padgain{3.2}
& 97.2\padgain{2.8} & 83.3\padgain{1.9}
& 82.1\padgain{15.7} & \underline{95.4}\padgain{4.2} \\
\hline
FLUX.2-klein~\cite{flux2kleinbase4b}
& 88.6 & 74.5 & 56.0 & 91.1
& 88.6 & 74.5 & 56.0 & 91.1
& 95.1 & \underline{83.5} & 70.5 & 92.5
& 95.1 & \underline{83.5} & 70.5 & 92.5 \\
+Ours
& 92.4\padgain{3.8} & \textbf{83.7}\padgain{9.2}
& \textbf{70.6}\padgain{14.6} & \textbf{94.6}\padgain{3.5}
& 93.3\padgain{4.7} & \textbf{84.9}\padgain{10.4}
& \textbf{70.9}\padgain{14.9} & \textbf{94.3}\padgain{3.2}
& \textbf{97.0}\padgain{1.9} & \textbf{83.9}\padgain{0.4}
& \textbf{80.2}\padgain{9.7} & \textbf{95.0}\padgain{2.5}
& \underline{97.5}\padgain{2.4} & \textbf{84.8}\padgain{1.3}
& \textbf{83.4}\padgain{12.9} & \textbf{96.2}\padgain{3.7} \\
\hline\hline
\end{tabular}%
}
\end{table*}

\begin{table*}[t]
\centering
\captionsetup{skip=3pt}
\caption{\textbf{Quantitative results on Real-IAD}~\cite{realiad} under 1-, 2-, and 4-shot settings. The best in \textbf{bold} and the second-highest is \underline{underlined}, while \textcolor{purple}{$\uparrow$} indicate gains.}
\label{tab:realiad_comparison}

\newcommand{\padgain}[1]{\textsuperscript{\textcolor{purple}{#1\ensuremath{\uparrow}}}}
\setlength{\tabcolsep}{3pt}

\resizebox{\linewidth}{!}{%
\begin{tabular}{l|ccccc|ccccc|ccccc}
\hline\hline
\multirow{2}{*}{Method}
& \multicolumn{5}{c|}{Real-IAD (1-shot)}
& \multicolumn{5}{c|}{Real-IAD (2-shot)}
& \multicolumn{5}{c}{Real-IAD (4-shot)} \\
\cline{2-16}
& O-AUC & P-AUC & AUPRO & I-AUC & I-AP
& O-AUC & P-AUC & AUPRO & I-AUC & I-AP
& O-AUC & P-AUC & AUPRO & I-AUC & I-AP \\
\hline
MVAD~\cite{mvad}
& 66.7 & 93.0 & 78.5 & 64.4 & 61.9
& 74.7 & 94.8 & 83.4 & 71.1 & 68.2
& 79.6 & 96.2 & 86.9 & 76.5 & 74.4 \\
MATCH~\cite{match}
& 70.4 & 95.7 & 83.7 & 70.6 & 54.4
& 77.1 & 96.5 & 87.0 & 76.0 & 56.5
& 82.8 & 97.2 & 89.6 & 80.8 & 59.8 \\
\hline
SubspaceAD~\cite{subspacead}
& 86.1 & 98.3 & 92.9 & 83.9 & 81.1
& \underline{89.8} & 98.6 & \underline{95.7} & 86.6 & 83.6
& \underline{91.1} & 98.7 & \underline{95.9} & 87.5 & 84.6 \\
FastRef~\cite{fastref}
& -- & 96.3 & -- & 77.8 & --
& -- & 96.8 & -- & 79.8 & --
& -- & 96.7 & -- & 81.3 & -- \\
RAD~\cite{rad}
& 72.2 & 95.4 & 83.7 & 66.5 & 61.6
& 85.2 & 96.5 & 87.1 & 70.8 & 65.2
& 88.2 & 97.1 & 89.2 & 75.3 & 69.0 \\
FoundAD~\cite{foundad}
& 75.6 & 97.4 & 89.4 & 74.3 & 69.8
& 75.7 & 97.3 & 89.2 & 74.1 & 69.3
& 76.4 & 97.2 & 88.8 & 74.0 & 69.2 \\
\hline
RD++~\cite{rd++}
& 71.8 & 94.6 & 82.5 & 69.5 & 66.4
& 77.2 & 95.6 & 85.4 & 73.7 & 70.8
& 81.7 & 96.2 & 86.7 & 77.8 & 74.6 \\
+Ours
& 78.2\padgain{6.4} & 96.8\padgain{2.2} & 88.4\padgain{5.9}
& 76.5\padgain{7.0} & 73.9\padgain{7.5}
& 82.6\padgain{5.4} & 97.5\padgain{1.9} & 90.1\padgain{4.7}
& 80.2\padgain{6.5} & 77.6\padgain{6.8}
& 86.4\padgain{4.7} & 97.6\padgain{1.4} & 90.9\padgain{4.2}
& 83.2\padgain{5.4} & 80.8\padgain{6.2} \\
\hline
MambaAD~\cite{mambaad}
& 75.1 & 95.2 & 81.5 & 71.8 & 69.2
& 80.8 & 96.3 & 84.8 & 76.3 & 74.2
& 84.1 & 97.1 & 87.2 & 80.2 & 78.3 \\
+Ours
& 80.7\padgain{5.6} & 97.6\padgain{2.4} & 88.0\padgain{6.5}
& 79.2\padgain{7.4} & 77.2\padgain{8.0}
& 84.2\padgain{3.4} & 97.9\padgain{1.6} & 89.4\padgain{4.6}
& 81.9\padgain{5.6} & 80.0\padgain{5.8}
& 87.3\padgain{3.2} & 98.2\padgain{1.1} & 90.4\padgain{3.2}
& 84.3\padgain{4.1} & 82.5\padgain{4.2} \\
\hline
INP-Former~\cite{inpformer}
& 84.4 & 98.3 & 92.6 & 82.5 & 79.2
& 87.4 & 98.5 & 93.6 & 85.8 & 82.7
& 88.6 & 98.7 & 93.7 & 86.9 & 83.6 \\
+Ours
& \underline{87.6}\padgain{3.2} & \textbf{98.5}\padgain{0.2} & 93.3\padgain{0.7}
& \underline{85.2}\padgain{2.8} & \textbf{83.4}\padgain{4.2}
& 88.8\padgain{1.4} & 98.6\padgain{0.1} & 93.8\padgain{0.2}
& 86.6\padgain{0.8} & 84.6\padgain{1.9}
& 89.8\padgain{1.2} & 98.7\padgain{0.0} & 93.8\padgain{0.1}
& 87.2\padgain{0.3} & 85.1\padgain{1.5} \\
\hline
Dinomaly2~\cite{dinomaly2}
& 86.6 & \underline{98.4} & \underline{94.4} & \underline{85.2} & \underline{82.5}
& 89.5 & \underline{98.8} & 95.4 & \underline{88.0} & \underline{85.4}
& 90.7 & \underline{99.0} & \underline{95.9} & \underline{89.1} & \underline{86.4} \\
+Ours
& \textbf{88.5}\padgain{1.9} & \textbf{98.5}\padgain{0.1} & \textbf{94.6}\padgain{0.2}
& \textbf{86.0}\padgain{0.8} & \textbf{83.4}\padgain{0.9}
& \textbf{91.1}\padgain{1.6} & \textbf{98.9}\padgain{0.1} & \textbf{95.8}\padgain{0.4}
& \textbf{89.3}\padgain{1.3} & \textbf{86.8}\padgain{1.4}
& \textbf{92.3}\padgain{1.6} & \textbf{99.1}\padgain{0.1} & \textbf{96.2}\padgain{0.3}
& \textbf{90.4}\padgain{1.3} & \textbf{88.1}\padgain{1.7} \\
\hline\hline
\end{tabular}%
}
\vspace{-5mm}
\end{table*}

\begin{table*}[t]
\centering
\captionsetup{skip=3pt}
\caption{\textbf{Quantitative results on M2AD}~\cite{m2ad} under 1-, 2-, and 4-shot settings. The best in \textbf{bold} and the second-highest is \underline{underlined}, while \textcolor{purple}{$\uparrow$} indicate gains.}
\label{tab:m2ad_comparison}

\newcommand{\padgain}[1]{\textsuperscript{\textcolor{purple}{#1\ensuremath{\uparrow}}}}
\setlength{\tabcolsep}{3pt}

\resizebox{\linewidth}{!}{%
\begin{tabular}{l|ccccc|ccccc|ccccc}
\hline\hline
\multirow{2}{*}{Method}
& \multicolumn{5}{c|}{M2AD (1-shot)}
& \multicolumn{5}{c|}{M2AD (2-shot)}
& \multicolumn{5}{c}{M2AD (4-shot)} \\
\cline{2-16}
& O-AUC & P-AUC & AUPRO & I-AUC & I-AP
& O-AUC & P-AUC & AUPRO & I-AUC & I-AP
& O-AUC & P-AUC & AUPRO & I-AUC & I-AP \\
\hline
MVAD~\cite{mvad}
& 59.8 & 91.7 & 71.9 & 53.6 & 62.9
& 62.2 & 92.1 & 72.8 & 58.1 & 66.8
& 66.9 & 93.3 & 75.8 & 63.0 & 71.3 \\
MATCH~\cite{match}
& 62.2 & 93.2 & 75.2 & 58.2 & 63.7
& 68.9 & 94.1 & 77.7 & 62.3 & 65.8
& 73.3 & 94.6 & 79.1 & 65.8 & 67.7 \\
\hline
SubspaceAD~\cite{subspacead}
& 79.5 & \underline{95.6} & 81.3 & \underline{70.2} & \underline{77.9}
& 87.4 & 95.8 & \underline{85.4} & \textbf{75.5} & 82.3
& \textbf{88.9} & 96.0 & \underline{85.7} & \underline{77.7} & 83.8 \\
RAD~\cite{rad}
& 61.2 & 93.1 & 76.0 & 59.1 & 66.1
& 71.4 & 94.3 & 79.4 & 65.1 & 71.6
& 76.6 & 94.6 & 81.0 & 69.9 & 76.0 \\
FoundAD~\cite{foundad}
& 76.3 & 94.8 & \underline{82.8} & 66.0 & 73.9
& 79.5 & 95.2 & 83.7 & 69.3 & 76.5
& 83.2 & 95.2 & 84.5 & 71.2 & 78.9 \\
\hline
RD++~\cite{rd++}
& 60.8 & 91.0 & 72.8 & 57.1 & 66.3
& 71.0 & 92.8 & 74.7 & 62.7 & 70.8
& 70.4 & 92.6 & 74.8 & 64.2 & 71.8 \\
+Ours
& 61.3\padgain{0.5} & 91.1\padgain{0.1} & 73.5\padgain{0.7}
& 58.0\padgain{0.9} & 66.9\padgain{0.6}
& 76.9\padgain{5.9} & 92.9\padgain{0.1} & 76.2\padgain{1.5}
& 65.3\padgain{2.6} & 73.9\padgain{3.1}
& 75.6\padgain{5.2} & 93.5\padgain{0.9} & 77.9\padgain{3.1}
& 68.0\padgain{3.8} & 76.1\padgain{4.3} \\
\hline
MambaAD~\cite{mambaad}
& 62.6 & 92.1 & 71.1 & 58.7 & 66.5
& 70.5 & 92.3 & 71.0 & 62.1 & 70.2
& 73.5 & 92.5 & 72.3 & 65.2 & 72.7 \\
+Ours
& 64.7\padgain{2.1} & 92.1\padgain{0.0} & 71.6\padgain{0.5}
& 59.6\padgain{0.9} & 67.9\padgain{1.4}
& 75.9\padgain{5.4} & 92.8\padgain{0.5} & 72.7\padgain{1.7}
& 64.3\padgain{2.2} & 72.9\padgain{2.7}
& 77.1\padgain{3.6} & 92.9\padgain{0.4} & 73.7\padgain{1.4}
& 67.2\padgain{2.0} & 75.3\padgain{2.6} \\
\hline
INP-Former~\cite{inpformer}
& 72.7 & 95.0 & 77.7 & 63.1 & 71.2
& 78.6 & 94.9 & 77.2 & 66.7 & 73.7
& 85.5 & \underline{96.3} & 83.5 & 73.8 & 81.4 \\
+Ours
& \textbf{82.8}\padgain{10.1} & \textbf{95.8}\padgain{0.8} & 81.6\padgain{3.9}
& \textbf{71.9}\padgain{8.8} & \textbf{80.0}\padgain{8.8}
& 87.3\padgain{8.7} & \underline{95.9}\padgain{1.0} & 81.3\padgain{4.1}
& \underline{74.8}\padgain{8.1} & \underline{82.7}\padgain{9.0}
& 87.7\padgain{2.2} & \textbf{96.4}\padgain{0.1} & 83.7\padgain{0.2}
& 77.2\padgain{3.4} & \underline{84.7}\padgain{3.3} \\
\hline
Dinomaly2~\cite{dinomaly2}
& 78.7 & 94.8 & 82.0 & 67.6 & 76.0
& \underline{88.1} & 95.5 & 84.1 & 71.5 & 79.1
& \underline{88.1} & 95.7 & 85.0 & 74.0 & 81.1 \\
+Ours
& \underline{80.4}\padgain{1.7} & 95.4\padgain{0.6} & \textbf{83.5}\padgain{1.5}
& 68.9\padgain{1.3} & 77.0\padgain{1.0}
& \textbf{89.7}\padgain{1.6} & \textbf{96.2}\padgain{0.7} & \textbf{86.5}\padgain{2.4}
& \textbf{75.5}\padgain{4.0} & \textbf{83.1}\padgain{4.0}
& \textbf{88.9}\padgain{0.8} & 96.2\padgain{0.5} & \textbf{86.8}\padgain{1.8}
& \textbf{78.5}\padgain{4.5} & \textbf{85.4}\padgain{4.3} \\
\hline\hline
\end{tabular}%
}
\end{table*}

\subsection{Experimental Settings}

\textbf{Datasets.}
Our experiments are conducted on 4 datasets across changes in viewpoint, product appearance, and illumination. Pose-agnostic AD datasets MAD\_sim~\cite{pad} and PIAD\_synt~\cite{piad}, contain 20 synthetic LEGO categories and 16 industrial objects, respectively, with different training and test viewpoints. For multi-view AD dataset, Real-IAD~\cite{realiad} contains 30 categories with five fixed views per instance, while M2AD~\cite{m2ad} contains 10 categories with 12 viewpoints and 10 illumination conditions per instance. 

\textbf{Metrics.}
Following ~\cite{wavelet,mrad}, we report object-level AUROC (O-AUC) and image-level AUC / average precision (I-AUC / I-AP) for detection, and pixel-level AUROC / area under the per-region overlap curve (P-AUC / AUPRO) for localization. Results are averaged across categories. See more results in Supplementary Sec.~\ref{sec:more experimental results}.

\textbf{Implementation Details.}
We use $K=4$ reference views on Real-IAD and $K=5$ on the other datasets. In DSAS we set $\lambda=1$ for multi-view AD datasets and $\lambda=2$ for pose-agnostic AD, with a shared $m=6$. For vision backbones~\cite{mambaad,inpformer,dinomaly2}, our coupled anchors are inserted into the end of each decoder block for joint training. The generative backbones~\cite{sd2.1,flux2kleinbase4b} instead keep frozen, while integrated anchors in parallel with attention layers are trained. See more details in Supplementary Sec.~\ref{sec:more implementation details}.

\subsection{Main Results}
Our CNS-Adapter is integrated into multiple backbones~\cite{sd2.1,flux2kleinbase4b,rd++,mambaad,inpformer,dinomaly2} and compared with representative approaches along with the standalone backbones on each dataset under limited training data.

\textbf{Pose-agnostic AD results.}
To simulate the sparse-view setting, only 10\% or 20\% normal samples of the pose-agnostic AD datasets are retained for training. We set FLUX.2-klein-4B-base~\cite{flux2kleinbase4b} and Stable Diffusion 2.1-base~\cite{sd2.1} as the generative backbones, evenly selecting the references from available samples. The comparison includes OmniposeAD~\cite{pad}, SplatPose~\cite{splatpose}, PIAD~\cite{piad}, DropGaussian~\cite{dropgaussian}, and Wave-Pose3D~\cite{wavelet}. As shown in Table~\ref{tab:pad_comparison}, FLUX with CNS-Adapter achieves new SOTA performance on image-level AUC/AP and AUPRO across all settings. Compared with the best 3D-based results, it improves these metrics by an average of \textcolor{purple}{3.7$\uparrow$}/\textcolor{purple}{2.0$\uparrow$}/\textcolor{purple}{5.7$\uparrow$}, respectively. Without fine-tuning the backbone, CNS-Adapter achieves \textcolor{purple}{2.9$\uparrow$}/\textcolor{purple}{4.6$\uparrow$}/\textcolor{purple}{11.6$\uparrow$}/\textcolor{purple}{2.9$\uparrow$} average improvement across four metrics relative to the generative baseline results.

\begin{figure*}[t]
  \centering
  \includegraphics[width=\linewidth]{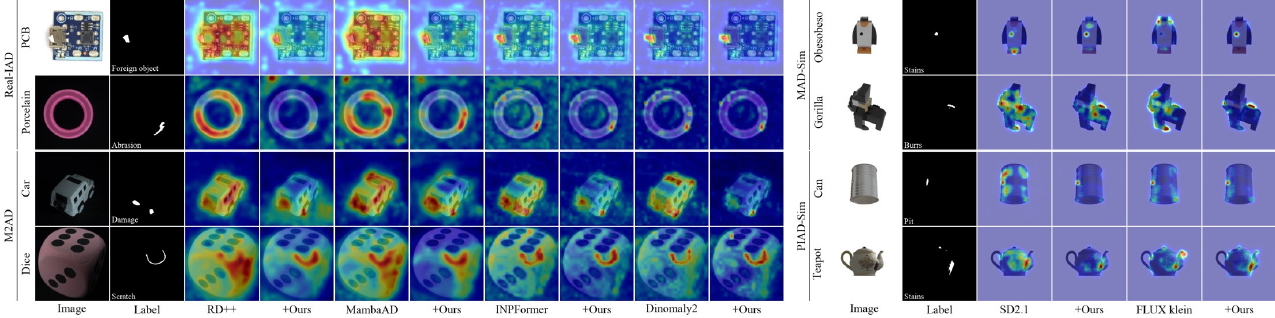}
    \captionsetup{skip=3pt}\caption{\textbf{Qualitative results of anomaly localization} with and without CNS-Adapter on four datasets under 2-shot (for~\cite{realiad,m2ad}) or 20\% sparse-view (for~\cite{pad,piad}) setting.}
    \label{fig:visualization}
    \vspace{-5mm}
\end{figure*}

\textbf{Multi-view AD results.}
We retain only $N$ groups of normal samples for training under the $N$-shot settings. The CNS-Adapter is integrated into four reconstruction-based AD methods of different vision backbones: CNN-based RD++~\cite{rd++}, Mamba-based MambaAD~\cite{mambaad}, ViT-based INP-Former~\cite{inpformer} and Dinomaly2~\cite{dinomaly2}, compared with specialized multi-view AD methods MVAD~\cite{mvad} and MATCH~\cite{match}, as well as recent few-shot AD approaches SubspaceAD~\cite{subspacead}, FastRef~\cite{fastref}, RAD~\cite{rad} and FoundAD~\cite{foundad}. As shown in Table~\ref{tab:realiad_comparison} and Table~\ref{tab:m2ad_comparison}, our CNS-Adapter variants achieve new SOTA results across the few-shot settings and datasets, with average improvement of \textcolor{purple}{1.6$\uparrow$}/\textcolor{purple}{0.2$\uparrow$}/\textcolor{purple}{0.6$\uparrow$}/\textcolor{purple}{1.0$\uparrow$}/\textcolor{purple}{1.4$\uparrow$}, respectively. Our variants also present consistent gains over these baselines by an average of \textcolor{purple}{3.7$\uparrow$}/\textcolor{purple}{0.7$\uparrow$}/\textcolor{purple}{2.2$\uparrow$}/\textcolor{purple}{3.6$\uparrow$}/\textcolor{purple}{4.0$\uparrow$} across all metrics.

These results demonstrate that our CNS-Adapter provides effective normal guidance across diverse reconstruction backbones and inspection settings, enabling general cross-view anomaly detection with limited training data.

\textbf{Visualization results.}
As shown in Fig.~\ref{fig:visualization}, we compare the detection output from different backbones with and without CNS-Adapter. Compared with the standalone backbones, our CNS-Adapter variants produce anomaly maps with fewer spurious responses in normal regions and more focused responses among genuine anomalies. Additional examples and detailed analysis are provided in Sec.~\ref{sec:more visualization results}.

\vspace{-1.5mm}
\subsection{Ablation Study}
\subsubsection{Overall Ablation}
\begin{figure}[t]
  \centering
  \includegraphics[width=\linewidth]{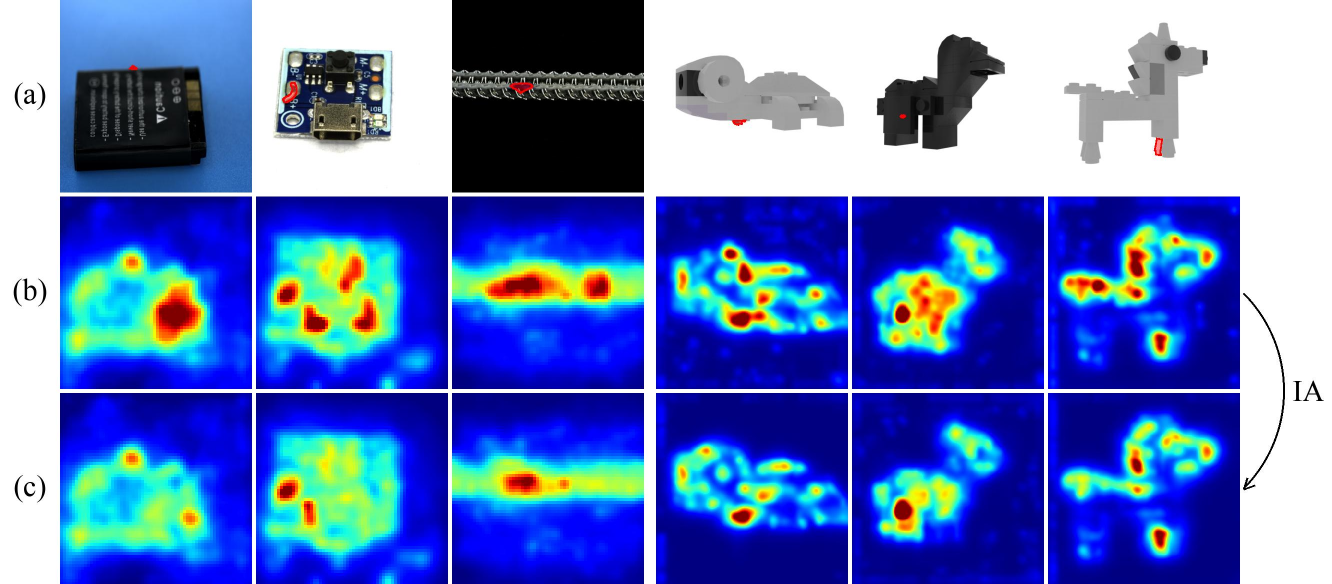}
    \captionsetup{skip=3pt}\caption{\textbf{Visualizations of the impact of identity anchors (IA)}. (a) Input anomaly samples and ground truth. (b) Output map without IA. (c) Output map with IA.}
    \label{fig:anchors}
    \vspace{-4mm}
\end{figure}

\begin{figure}[t]
  \centering
  \includegraphics[width=\linewidth]{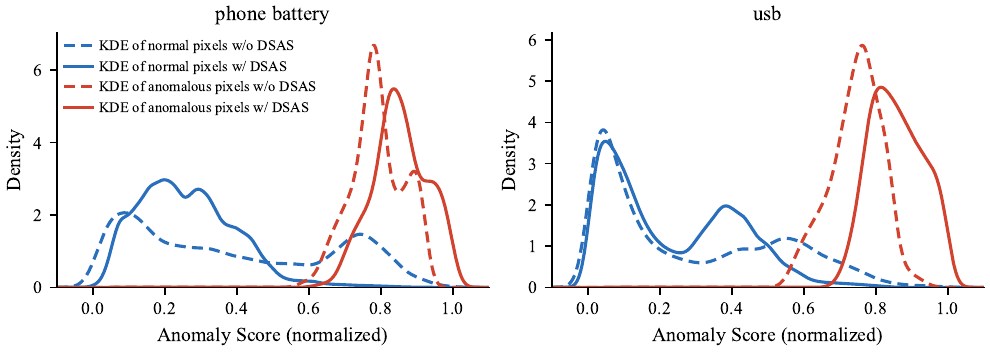}
    \captionsetup{skip=3pt}\caption{\textbf{Visualizations of the impact of dual-source anomaly scoring}. We plot the Kernel Density Estimation (KDE) for the phone battery and usb categories in the Real-IAD dataset to estimate the probability density of the anomaly scores.}
    \label{fig:dsas}
    \vspace{-5mm}
\end{figure}

As shown in Table~\ref{tab:overall_ablation}, we conduct comprehensive experiments to separately examine the contributions of the proposed correspondence anchor (CA), identity anchor (IA) and dual-source anomaly scoring (DSAS). The baselines compared adopt the synthetic anomaly strategy, while the other ablation settings follow the scheme in Sec.~\ref{sec:training scheme}. Compared to baseline performance, the integration of CA improves overall performance, which arises from the reliable normal reference evidence injected under CNS guidance. The coupled IA further increases the detection precision especially for arbitrary view settings. This profits from the selective preservation of query-specific normal content, where Fig.~\ref{fig:anchors} provides a more intuitive demonstration of this CNS-guided retention. Moreover, the final-stage DSAS also contributes a lot for the performance improvement. As visually illustrated in Fig.~\ref{fig:dsas}, the overlap between output normal and anomaly pixel-score distributions can be inhibited by the extra source of direct references. The best results across all metrics validate the complementary roles of these designed components in CNS-Adapter.

\begin{table}[t]
\centering
\captionsetup{skip=3pt}\caption{\textbf{Overall ablation} on MAD\_sim (10\%, FLUX.2-klein) and Real-IAD (1-shot, MambaAD). All metrics are AUROC.}
\label{tab:overall_ablation}
\resizebox{\linewidth}{!}{%
\begin{tabular}{ccc|cc|ccc}
\hline\hline
\multicolumn{3}{c|}{Components}
& \multicolumn{2}{c|}{MAD\_sim}
& \multicolumn{3}{c}{Real-IAD} \\
\cline{1-8}
CA & IA & DSAS
& Pixel & Image
& Object & Pixel & Image \\
\hline
          &           &           & 88.6 & 56.0 & 75.2 & 95.6 & 72.4 \\
          &           & $\checkmark$ & 88.9 & 55.8 & 78.4 & 97.2 & 76.9 \\
$\checkmark$ &           &        & 89.3 & 61.0 & 79.9 & 96.5 & 75.8 \\
$\checkmark$ &           & $\checkmark$ & 89.8 & 61.8 & 80.1 & 97.0 & 78.3 \\
$\checkmark$ & $\checkmark$ &     & 92.1 & 69.1 & 79.8 & 96.6 & 76.2 \\
\hline
$\checkmark$ & $\checkmark$ & $\checkmark$ & 92.4 & 70.6 & 80.7 & 97.6 & 79.2 \\
\hline\hline
\end{tabular}%
}
\vspace{-2mm}
\end{table}

\begin{table}[t]
\centering
\captionsetup{skip=3pt}\caption{\textbf{Different association intervention results} on MAD\_sim (10\%, FLUX.2-klein) and Real-IAD (1-shot, MambaAD). 
}
\label{tab:association}
\resizebox{0.9\linewidth}{!}{%
\begin{tabular}{c|cc|ccc}
\hline\hline
\multirow{2}{*}{Association}
& \multicolumn{2}{c|}{MAD\_sim}
& \multicolumn{3}{c}{Real-IAD} \\
\cline{2-6}
& Pixel & Image
& Object & Pixel & Image \\
\hline
Uniform  & 88.8 & 58.2 & 78.0 & 97.3 & 77.2 \\
Shuffled & 88.3 & 58.0 & 67.9 & 94.6 & 65.1 \\
\hline
Original & 92.4 & 70.6 & 80.7 & 97.6 & 79.2 \\
\hline\hline
\end{tabular}%
}
\vspace{-5mm}
\end{table}

\subsubsection{Analysis of Cross-View Normal Support}
We conduct a series of experiments for a deeper analysis of the proposed CNS, which consists of cross-view correspondences, supported normal content and their reliability.

\begin{figure}[t]
  \centering
  \includegraphics[width=\linewidth]{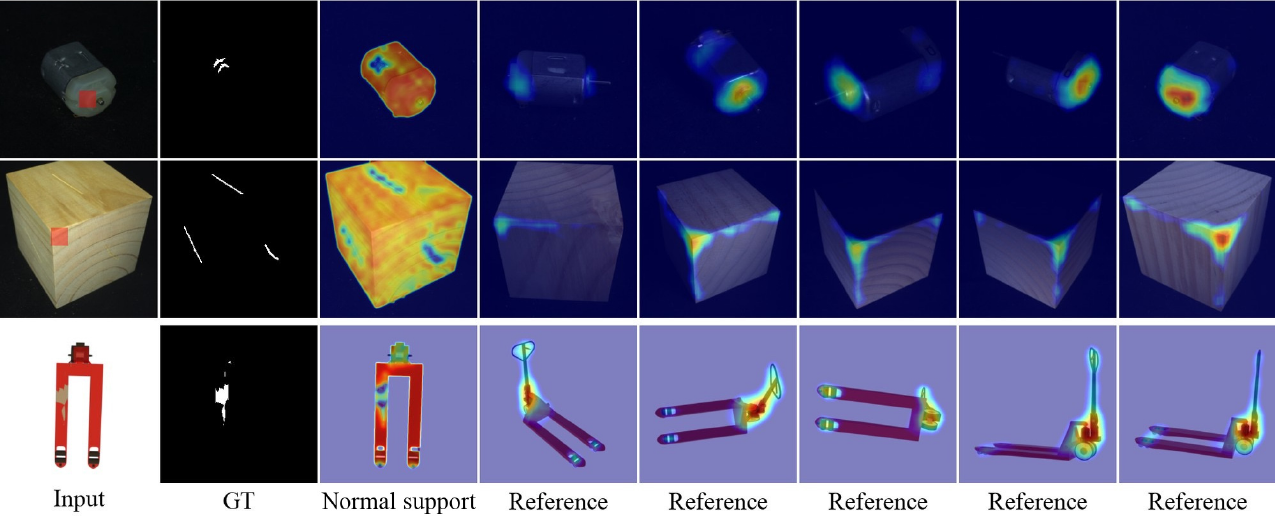}
    \captionsetup{skip=3pt}\caption{\textbf{Visualizations of CNS.} Normal support indicates the query-specific evidence, while following columns represent reference normal content matched with red box in the input.}
    \label{fig:cns}
    \vspace{-3mm}
\end{figure}

\textbf{Visualization of the CNS.}
Fig.~\ref{fig:cns} visualizes CNS within the coupled anchors. Despite changes in orientation and position, the correspondence anchor effectively associates the annotated query regions with corresponding reference content. These associations support our CA design, where mutual-consistency filtering and reliability-weighted attention retrieve compatible normal evidence across views. The CNS further guides identity anchor to assign higher support to intact query regions and lower support near anomalies. This pattern supports our query-reference agreement to distinguish normal details from potential anomaly content within the query. Together, these observations demonstrate how CNS couples reference retrieval with selective query preservation to guide normal reconstruction.

\textbf{Correspondence and Matching Reliability.}
As shown in Table~\ref{tab:association}, we adjust the CA mechanisms to intervene the CNS associations. In \emph{Uniform} setting, we assign equal scores in Eq.~\ref{eq:matchscores} to the matched regions, while preserving their original values but disrupting the matched indices in \emph{Shuffled} setting. The degraded performance in both settings reveals that naive reference-based strategy like uniform aggregation or arbitrary injection can conversely weaken the normal guidance. These results highlight the importance of both adaptive weighting and accurate correspondences in our CNS rather than naive implementation.

\begin{figure}[t]
  \centering
  \includegraphics[width=\linewidth]{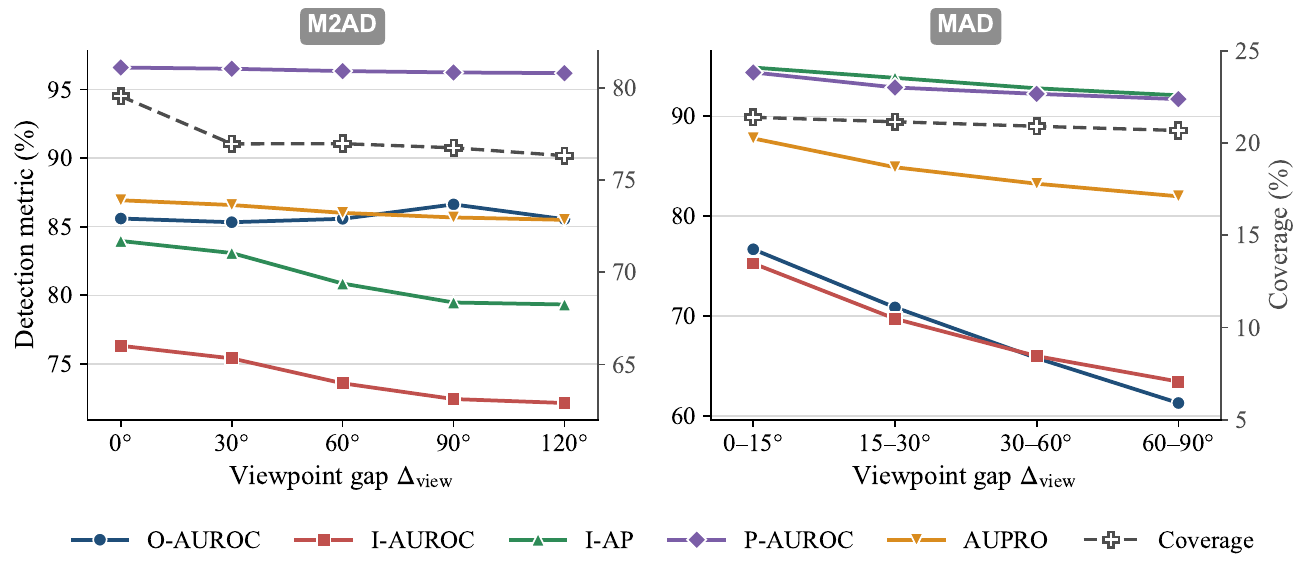}
    \captionsetup{skip=3pt}\caption{\textbf{Performance under different viewpoint gaps} on MAD\_sim (10\%, FLUX.2-klein) and M2AD (1-shot, Dinomaly2). The coverage metric uses the right vertical axis.}
    \label{fig:viewgap}
    \vspace{-3mm}
\end{figure}

\begin{figure}[t]
  \centering
  \includegraphics[width=\linewidth]{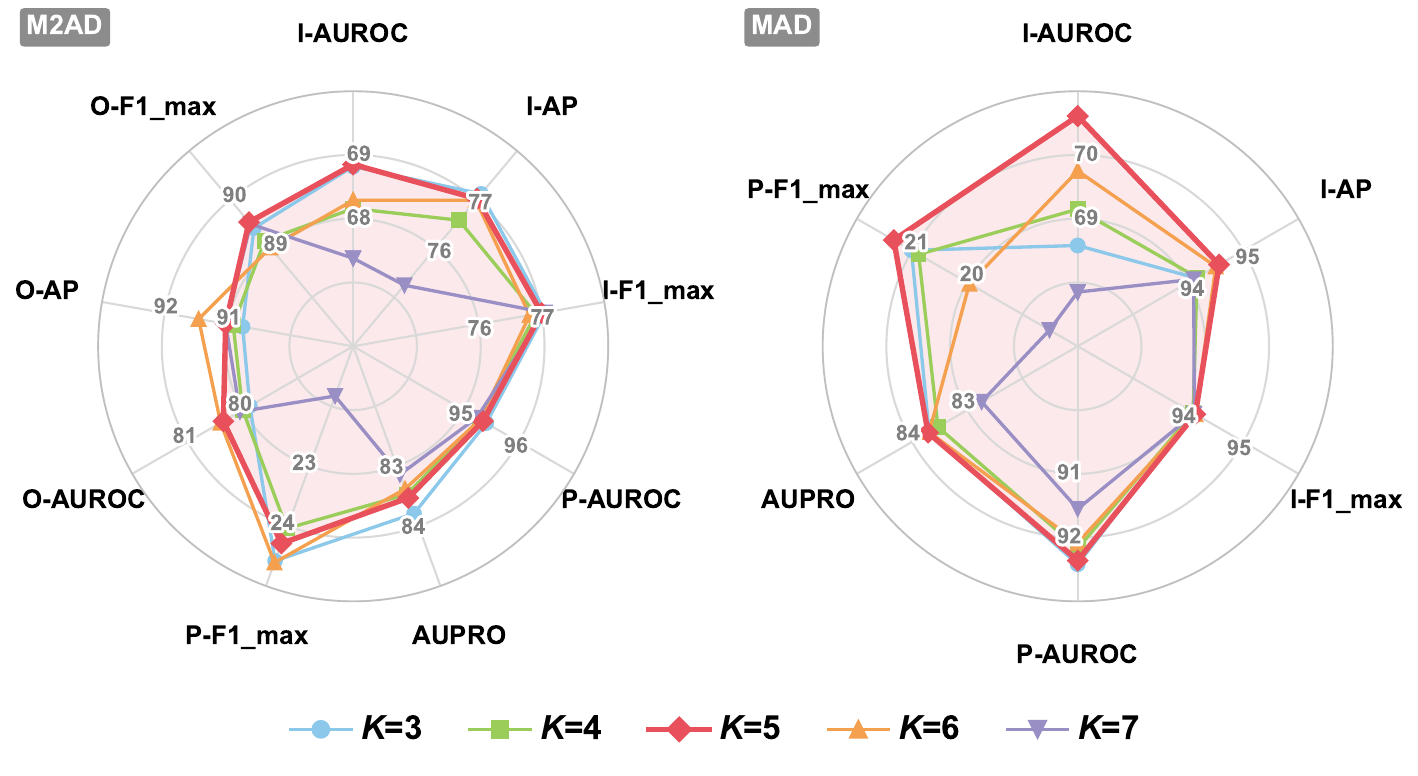}
    \captionsetup{skip=3pt}\caption{\textbf{Effect of reference count $K$} on MAD\_sim (10\%, FLUX.2-klein) and M2AD (1-shot, Dinomaly2).}
    \label{fig:reference number}
    \vspace{-5mm}
\end{figure}

\textbf{Influence of Reference Configurations.}
We also extend to different reference view configurations for analysis, since references are the primary normal evidence source within CNS. Figure~\ref{fig:viewgap} shows that larger viewpoint gaps affect detection performance by reducing valid associations between query and reference tokens. The coverage metric denotes the percentage of matched query tokens. Figure~\ref{fig:reference number} shows that five references can already provide sufficient cross-view evidence, while additional views offer no consistent gain. Together, these experiments essentially reflect the influence of available normal evidence in CNS, while also demonstrating our adaptability to different configurations of reference counts and viewpoints. See more details in Supplementary Sec.~\ref{sec:more reference settings}.

\section{Conclusion}
We presented CNS-Adapter, a plug-in method that fully explores the Cross-view Normal Support (CNS) for cross-view anomaly detection with limited training data. The inner CNS combines cross-view matched normal content with matching correspondence and their reliability, guiding the backbone throughout the entire reconstruction process. Coupled correspondence and identity anchors are designed to progressively integrate mid-stage normal evidence, while a dual-source scoring head extends CNS to the final anomaly assessment. Experiments on multiple benchmarks and backbones demonstrate the effectiveness and versatility of CNS-Adapter in both multi-view and pose-agnostic AD tasks. These results support CNS as a general solution for cross-view normality modeling with limited data under different inspection settings.

\section*{LLM Usage Statement}

ChatGPT and Claude were used to assist us with manuscript polishing, data and visualization preparation. The authors verified all citations, technical descriptions, analysis, experiment data, figures and take full responsibility for the paper.
{
    \small
    \bibliographystyle{ieeenat_fullname}
    \bibliography{main}

\begin{thebibliography}{50}
\providecommand{\natexlab}[1]{#1}
\providecommand{\url}[1]{\texttt{#1}}
\expandafter\ifx\csname urlstyle\endcsname\relax
  \providecommand{\doi}[1]{doi: #1}\else
  \providecommand{\doi}{doi: \begingroup \urlstyle{rm}\Url}\fi

\bibitem[Batzner et~al.(2024)Batzner, Heckler, and K{\"o}nig]{efficientad}
Kilian Batzner, Lars Heckler, and Rebecca K{\"o}nig.
\newblock Efficientad: Accurate visual anomaly detection at millisecond-level latencies.
\newblock In \emph{2024 IEEE/CVF Winter Conference on Applications of Computer Vision (WACV)}, pages 127--137. IEEE, 2024.

\bibitem[Beizaee et~al.(2025)Beizaee, Lodygensky, Desrosiers, and Dolz]{correcting}
Farzad Beizaee, Gregory~A Lodygensky, Christian Desrosiers, and Jose Dolz.
\newblock Correcting deviations from normality: A reformulated diffusion model for multi-class unsupervised anomaly detection.
\newblock In \emph{2025 IEEE/CVF Conference on Computer Vision and Pattern Recognition (CVPR)}, pages 19088--19097. IEEE, 2025.

\bibitem[Bergmann et~al.(2019)Bergmann, Fauser, Sattlegger, and Steger]{mvtec}
Paul Bergmann, Michael Fauser, David Sattlegger, and Carsten Steger.
\newblock Mvtec ad—a comprehensive real-world dataset for unsupervised anomaly detection.
\newblock In \emph{2019 IEEE/CVF Conference on Computer Vision and Pattern Recognition (CVPR)}, pages 9584--9592. IEEE, 2019.

\bibitem[{Black Forest Labs}(2026)]{flux2kleinbase4b}
{Black Forest Labs}.
\newblock {FLUX.2-klein-base-4B}.
\newblock \url{https://huggingface.co/black-forest-labs/FLUX.2-klein-base-4B}, 2026.
\newblock Hugging Face model card. Accessed: November 15, 2026.

\bibitem[Cai et~al.(2026{\natexlab{a}})Cai, Zhang, Wu, and Chai]{xmatchad}
Mingxiu Cai, Zhe Zhang, Gaochang Wu, and Tianyou Chai.
\newblock Xmatchad: A cross-modal matching perspective on reconstruction-based anomaly detection.
\newblock \emph{IEEE Transactions on Image Processing}, 2026{\natexlab{a}}.

\bibitem[Cai et~al.(2026{\natexlab{b}})Cai, Zhang, Wu, Chai, and Zhu]{raid}
Mingxiu Cai, Zhe Zhang, Gaochang Wu, Tianyou Chai, and Xiatian Zhu.
\newblock Raid: Retrieval-augmented anomaly detection.
\newblock \emph{arXiv preprint arXiv:2602.19611}, 2026{\natexlab{b}}.

\bibitem[Cao et~al.(2026)Cao, Cheng, Zhang, Xu, Zhang, Sun, Tan, Huang, Huang, and Shen]{m2ad}
Yunkang Cao, Yuqi Cheng, Yuxin Zhang, Xiaohao Xu, Yiheng Zhang, Yihan Sun, Yuxiang Tan, Xiaonan Huang, Chao Huang, and Weiming Shen.
\newblock Visual anomaly detection under complex view-illumination interplay: A large-scale benchmark.
\newblock \emph{Pattern Recognition}, page 113666, 2026.

\bibitem[Chen et~al.(2026)Chen, Xu, Zheng, Liu, and Wu]{vsad}
Xintao Chen, Xiaohao Xu, Bozhong Zheng, Yun Liu, and Yingna Wu.
\newblock Unsupervised multi-view visual anomaly detection via progressive homography-guided alignment.
\newblock In \emph{Proceedings of the AAAI Conference on Artificial Intelligence}, pages 3065--3073, 2026.

\bibitem[Fang et~al.(2023)Fang, Wang, Li, Liu, Hu, and Xiao]{fastrecon}
Zheng Fang, Xiaoyang Wang, Haocheng Li, Jiejie Liu, Qiugui Hu, and Jimin Xiao.
\newblock Fastrecon: Few-shot industrial anomaly detection via fast feature reconstruction.
\newblock In \emph{2023 IEEE/CVF International Conference on Computer Vision (ICCV)}, pages 17435--17444. IEEE, 2023.

\bibitem[Gao(2024{\natexlab{a}})]{metauas}
Bin-Bin Gao.
\newblock Metauas: Universal anomaly segmentation with one-prompt meta-learning.
\newblock \emph{Advances in Neural Information Processing Systems}, 37:\penalty0 39812--39836, 2024{\natexlab{a}}.

\bibitem[Gao(2024{\natexlab{b}})]{onenip}
Bin-Bin Gao.
\newblock Learning to detect multi-class anomalies with just one normal image prompt.
\newblock In \emph{European Conference on Computer Vision}, pages 454--470. Springer, 2024{\natexlab{b}}.

\bibitem[Guo et~al.(2025{\natexlab{a}})Guo, Lu, Fan, Li, Di, Song, Zhang, Zhu, Yan, Chen, et~al.]{dinomaly2}
Jia Guo, Shuai Lu, Lei Fan, Zelin Li, Donglin Di, Yang Song, Weihang Zhang, Wenbing Zhu, Hong Yan, Fang Chen, et~al.
\newblock One dinomaly2 detect them all: A unified framework for full-spectrum unsupervised anomaly detection.
\newblock \emph{arXiv preprint arXiv:2510.17611}, 2025{\natexlab{a}}.

\bibitem[Guo et~al.(2025{\natexlab{b}})Guo, Lu, Zhang, Chen, Li, and Liao]{dinomaly}
Jia Guo, Shuai Lu, Weihang Zhang, Fang Chen, Huiqi Li, and Hongen Liao.
\newblock Dinomaly: The less is more philosophy in multi-class unsupervised anomaly detection.
\newblock In \emph{2025 IEEE/CVF Conference on Computer Vision and Pattern Recognition (CVPR)}, pages 20405--20415. IEEE, 2025{\natexlab{b}}.

\bibitem[He et~al.(2024)He, Bai, Zhang, He, Chen, Gan, Wang, Li, Tian, and Xie]{mambaad}
Haoyang He, Yuhu Bai, Jiangning Zhang, Qingdong He, Hongxu Chen, Zhenye Gan, Chengjie Wang, Xiangtai Li, Guanzhong Tian, and Lei Xie.
\newblock Mambaad: Exploring state space models for multi-class unsupervised anomaly detection.
\newblock \emph{Advances in Neural Information Processing Systems}, 37:\penalty0 71162--71187, 2024.

\bibitem[He et~al.(2026)He, Zhang, Tian, Wang, and Xie]{mvad}
Haoyang He, Jiangning Zhang, Guanzhong Tian, Chengjie Wang, and Lei Xie.
\newblock Learning multi-view anomaly detection with efficient adaptive selection.
\newblock \emph{IEEE Transactions on Multimedia}, 2026.

\bibitem[Hu(2026)]{immoe}
Lei Hu.
\newblock Immoe: Incomplete multi-view anomaly detection via mixture of view experts fusion.
\newblock In \emph{European Conference on Computer Vision}, pages 40--57. Springer, 2026.

\bibitem[Huang et~al.(2022)Huang, Guan, Jiang, Zhang, Spratling, and Wang]{regad}
Chaoqin Huang, Haoyan Guan, Aofan Jiang, Ya Zhang, Michael Spratling, and Yan-Feng Wang.
\newblock Registration based few-shot anomaly detection.
\newblock In \emph{European conference on computer vision}, pages 303--319. Springer, 2022.

\bibitem[Huang et~al.(2025)Huang, Guo, Wang, Yi, Ma, Cao, and Sheng]{mv-adapter}
Zehuan Huang, Yuan-Chen Guo, Haoran Wang, Ran Yi, Lizhuang Ma, Yan-Pei Cao, and Lu Sheng.
\newblock Mv-adapter: Multi-view consistent image generation made easy.
\newblock In \emph{2025 IEEE/CVF International Conference on Computer Vision (ICCV)}, pages 16377--16387. IEEE, 2025.

\bibitem[Jeong et~al.(2023)Jeong, Zou, Kim, Zhang, Ravichandran, and Dabeer]{winclip}
Jongheon Jeong, Yang Zou, Taewan Kim, Dongqing Zhang, Avinash Ravichandran, and Onkar Dabeer.
\newblock Winclip: Zero-/few-shot anomaly classification and segmentation.
\newblock In \emph{2023 IEEE/CVF Conference on Computer Vision and Pattern Recognition (CVPR)}, pages 19606--19616. IEEE, 2023.

\bibitem[Jiang et~al.(2024)Jiang, Xie, Li, Li, Chen, and Xia]{igspad}
Bolin Jiang, Yuqiu Xie, Jiawei Li, Naiqi Li, Bin Chen, and Shu-Tao Xia.
\newblock Igspad: inverting 3d gaussian splatting for pose-agnostic anomaly detection.
\newblock In \emph{Proceedings of the 32nd ACM International Conference on Multimedia}, pages 10229--10237, 2024.

\bibitem[Kruse et~al.(2024)Kruse, Rudolph, Woiwode, and Rosenhahn]{splatpose}
Mathis Kruse, Marco Rudolph, Dominik Woiwode, and Bodo Rosenhahn.
\newblock Splatpose \& detect: Pose-agnostic 3d anomaly detection.
\newblock In \emph{2024 IEEE/CVF Conference on Computer Vision and Pattern Recognition Workshops (CVPRW)}, pages 3950--3960. IEEE, 2024.

\bibitem[Kruse et~al.(2026)Kruse, Schween, and Rosenhahn]{match}
Mathis Kruse, Melissa Schween, and Bodo Rosenhahn.
\newblock Match: flow matching for multi-view anomaly detection.
\newblock In \emph{European Conference on Computer Vision}, pages 279--299. Springer, 2026.

\bibitem[Lendering et~al.(2026)Lendering, Akdag, and Bondarau]{subspacead}
Camile Lendering, Erkut Akdag, and Egor Bondarau.
\newblock Subspacead: Training-free few-shot anomaly detection via subspace modeling.
\newblock In \emph{Proceedings of the IEEE/CVF Conference on Computer Vision and Pattern Recognition}, pages 28557--28566, 2026.

\bibitem[Li et~al.(2026)Li, Tian, Dai, Chen, Bao, and Liu]{fastref}
Yufei Li, Long Tian, Yuyang Dai, Wenchao Chen, Liang Bao, and Xiyang Liu.
\newblock Fastref: Fast prototype refinement for few-shot industrial anomaly detection.
\newblock In \emph{Proceedings of the IEEE/CVF Conference on Computer Vision and Pattern Recognition}, pages 43040--43049, 2026.

\bibitem[Liu et~al.(2024)Liu, Hu, Chen, and Zelek]{splatpose+}
Yizhe Liu, Yan~Song Hu, Yuhao Chen, and John Zelek.
\newblock Splatpose+: real-time image-based pose-agnostic 3d anomaly detection.
\newblock In \emph{European Conference on Computer Vision}, pages 378--391. Springer, 2024.

\bibitem[Luo et~al.(2025)Luo, Cao, Yao, Zhang, Lou, Cheng, Shen, and Yu]{inpformer}
Wei Luo, Yunkang Cao, Haiming Yao, Xiaotian Zhang, Jianan Lou, Yuqi Cheng, Weiming Shen, and Wenyong Yu.
\newblock Exploring intrinsic normal prototypes within a single image for universal anomaly detection.
\newblock In \emph{2025 IEEE/CVF Conference on Computer Vision and Pattern Recognition (CVPR)}, pages 9974--9983. IEEE, 2025.

\bibitem[Mao et~al.(2025)Mao, Lian, Wang, Liu, Zheng, and Wei]{idif}
Kai Mao, Yiyang Lian, Yangyang Wang, Meiqin Liu, Nanning Zheng, and Ping Wei.
\newblock Unveiling multi-view anomaly detection: Intra-view decoupling and inter-view fusion.
\newblock In \emph{Proceedings of the AAAI Conference on Artificial Intelligence}, pages 12381--12389, 2025.

\bibitem[Mildenhall et~al.(2021)Mildenhall, Srinivasan, Tancik, Barron, Ramamoorthi, and Ng]{nerf}
Ben Mildenhall, Pratul~P Srinivasan, Matthew Tancik, Jonathan~T Barron, Ravi Ramamoorthi, and Ren Ng.
\newblock Nerf: Representing scenes as neural radiance fields for view synthesis.
\newblock \emph{Communications of the ACM}, 65\penalty0 (1):\penalty0 99--106, 2021.

\bibitem[Park et~al.(2025)Park, Ryu, and Kim]{dropgaussian}
Hyunwoo Park, Gun Ryu, and Wonjun Kim.
\newblock Dropgaussian: Structural regularization for sparse-view gaussian splatting.
\newblock In \emph{2025 IEEE/CVF Conference on Computer Vision and Pattern Recognition (CVPR)}, pages 21600--21609. IEEE, 2025.

\bibitem[Ribeiro et~al.(2026)Ribeiro, Akdag, and Bondarev]{flownomaly}
Bernardo~Perrone Ribeiro, Erkut Akdag, and Egor Bondarev.
\newblock Flownomaly: Single-step conditional-mean recovery for few-shot anomaly detection.
\newblock \emph{arXiv preprint arXiv:2610.32964}, 2026.

\bibitem[Rombach et~al.(2022)Rombach, Blattmann, Lorenz, Esser, and Ommer]{sd2.1}
Robin Rombach, Andreas Blattmann, Dominik Lorenz, Patrick Esser, and Bj{\"o}rn Ommer.
\newblock High-resolution image synthesis with latent diffusion models.
\newblock In \emph{2022 IEEE/CVF conference on computer vision and pattern recognition (CVPR)}, pages 10674--10685. ieee, 2022.

\bibitem[Roth et~al.(2022)Roth, Pemula, Zepeda, Sch{\"o}lkopf, Brox, and Gehler]{patchcore}
Karsten Roth, Latha Pemula, Joaquin Zepeda, Bernhard Sch{\"o}lkopf, Thomas Brox, and Peter Gehler.
\newblock Towards total recall in industrial anomaly detection.
\newblock In \emph{2022 IEEE/CVF Conference on Computer Vision and Pattern Recognition (CVPR)}, pages 14298--14308. IEEE, 2022.

\bibitem[Shao et~al.(2026)Shao, Zhang, Chen, Lv, Meng, Liu, Zhan, and Jian]{wavelet}
Mingwen Shao, Qiao Zhang, Xinyuan Chen, Xiang Lv, Lingzhuang Meng, Chang Liu, Qinglin Zhan, and Ling Jian.
\newblock Wavelet-driven 3d anomaly detection under pose-agnostic and sparse-view.
\newblock In \emph{Proceedings of the IEEE/CVF Conference on Computer Vision and Pattern Recognition}, pages 43083--43092, 2026.

\bibitem[Tien et~al.(2023)Tien, Nguyen, Tran, Huy, Duong, Nguyen, and Truong]{rd++}
Tran~Dinh Tien, Anh~Tuan Nguyen, Nguyen~Hoang Tran, Ta~Duc Huy, Soan Duong, Chanh D~Tr Nguyen, and Steven~QH Truong.
\newblock Revisiting reverse distillation for anomaly detection.
\newblock In \emph{Proceedings of the IEEE/CVF conference on computer vision and pattern recognition}, pages 24511--24520, 2023.

\bibitem[Wang et~al.(2024{\natexlab{a}})Wang, Zhu, Gao, Gan, Zhang, Gu, Qian, Chen, and Ma]{realiad}
Chengjie Wang, Wenbing Zhu, Bin-Bin Gao, Zhenye Gan, Jiangning Zhang, Zhihao Gu, Shuguang Qian, Mingang Chen, and Lizhuang Ma.
\newblock Real-iad: A real-world multi-view dataset for benchmarking versatile industrial anomaly detection.
\newblock In \emph{2024 IEEE/CVF conference on computer vision and pattern recognition (CVPR)}, pages 22883--22892. IEEE, 2024{\natexlab{a}}.

\bibitem[Wang et~al.(2026{\natexlab{a}})Wang, Shen, Yan, and Pang]{ideal}
Huan Wang, Jun Shen, Jun Yan, and Guansong Pang.
\newblock Beyond normal references: Discriminative few-shot anomaly detection.
\newblock \emph{arXiv preprint arXiv:2605.23231}, 2026{\natexlab{a}}.

\bibitem[Wang et~al.(2025{\natexlab{a}})Wang, Chen, Karaev, Vedaldi, Rupprecht, and Novotny]{vggt}
Jianyuan Wang, Minghao Chen, Nikita Karaev, Andrea Vedaldi, Christian Rupprecht, and David Novotny.
\newblock Vggt: Visual geometry grounded transformer.
\newblock In \emph{2025 IEEE/CVF Conference on Computer Vision and Pattern Recognition (CVPR)}, pages 5294--5306. IEEE, 2025{\natexlab{a}}.

\bibitem[Wang et~al.(2026{\natexlab{b}})Wang, Qian, Yu, Lu, Wang, Zhang, and Huang]{padformer}
Ruiqi Wang, Yiming Qian, Fenggen Yu, Yuxuan Lu, Dakuo Wang, Hao Zhang, and Jing Huang.
\newblock Padformer: Pose-agnostic anomaly detection from sparse view images.
\newblock In \emph{European Conference on Computer Vision}, pages 187--205. Springer, 2026{\natexlab{b}}.

\bibitem[Wang et~al.(2024{\natexlab{b}})Wang, Li, Luo, Lv, and Zhang]{produce}
Shuyuan Wang, Qi Li, Huiyuan Luo, Chengkan Lv, and Zhengtao Zhang.
\newblock Produce once, utilize twice for anomaly detection.
\newblock \emph{IEEE Transactions on Circuits and Systems for Video Technology}, 34\penalty0 (11):\penalty0 11751--11767, 2024{\natexlab{b}}.

\bibitem[Wang et~al.(2025{\natexlab{b}})Wang, Hu, Yan, Lu, Zeng, Hong, and Zheng]{uniad}
Xiaodong Wang, Hongmin Hu, Fei Yan, Junwen Lu, Zhiqiang Zeng, Weidong Hong, and Zhedong Zheng.
\newblock Uniad: Integrating geometric and semantic cues for unified anomaly detection.
\newblock In \emph{Proceedings of the 33rd ACM International Conference on Multimedia}, pages 4408--4417, 2025{\natexlab{b}}.

\bibitem[Xu et~al.(2026)Xu, Lv, Chen, Zhang, and Zhang]{mrad}
Chaoran Xu, Chengkan Lv, Qiyu Chen, Feng Zhang, and Zhengtao Zhang.
\newblock Mrad: Zero-shot anomaly detection with memory-driven retrieval.
\newblock \emph{arXiv preprint arXiv:2602.00522}, 2026.

\bibitem[Yang et~al.(2025)Yang, Cao, Bai, Su, and Tagliasacchi]{piad}
Kaichen Yang, Junjie Cao, Zeyu Bai, Zhixun Su, and Andrea Tagliasacchi.
\newblock Piad: pose and illumination agnostic anomaly detection.
\newblock In \emph{2025 IEEE/CVF Conference on Computer Vision and Pattern Recognition (CVPR)}, pages 4734--4743. IEEE, 2025.

\bibitem[Yao et~al.(2024)Yao, Cao, Luo, Zhang, Yu, and Shen]{prior}
Haiming Yao, Yunkang Cao, Wei Luo, Weihang Zhang, Wenyong Yu, and Weiming Shen.
\newblock Prior normality prompt transformer for multiclass industrial image anomaly detection.
\newblock \emph{IEEE Transactions on Industrial Informatics}, 20\penalty0 (10):\penalty0 11866--11876, 2024.

\bibitem[Zavrtanik et~al.(2021)Zavrtanik, Kristan, and Sko{\v{c}}aj]{draem}
Vitjan Zavrtanik, Matej Kristan, and Danijel Sko{\v{c}}aj.
\newblock Dr{\ae}m--a discriminatively trained reconstruction embedding for surface anomaly detection.
\newblock In \emph{2021 IEEE/CVF International Conference on Computer Vision (ICCV)}, pages 8310--8319. IEEE, 2021.

\bibitem[Zhai et~al.(2026)Zhai, Zhou, Deng, Heckler-Kram, Navab, and Busam]{foundad}
Guangyao Zhai, Yue Zhou, Xinyan Deng, Lars Heckler-Kram, Nassir Navab, and Benjamin Busam.
\newblock Foundation visual encoders are secretly few-shot anomaly detectors.
\newblock In \emph{International Conference on Learning Representations}, pages 97353--97376, 2026.

\bibitem[Zhang et~al.(2026{\natexlab{a}})Zhang, Li, Henderson, Aragon-Camarasa, and Long]{rad}
Xingwu Zhang, Guanxuan Li, Paul Henderson, Gerardo Aragon-Camarasa, and Zijun Long.
\newblock Is task-specific training necessary for anomaly detection?
\newblock \emph{arXiv preprint arXiv:2601.22763}, 2026{\natexlab{a}}.

\bibitem[Zhang et~al.(2026{\natexlab{b}})Zhang, Qi, Ma, Fang, Zhang, Zeng, and Li]{rpe-pad}
Zhipeng Zhang, Mengzan Qi, Rongkang Ma, Yingying Fang, Guixu Zhang, Tieyong Zeng, and Zhi Li.
\newblock Rpe-pad: Relative pose estimation for pose-agnostic anomaly detection.
\newblock In \emph{Proceedings of the AAAI Conference on Artificial Intelligence}, pages 13043--13051, 2026{\natexlab{b}}.

\bibitem[Zhou et~al.(2025)Zhou, Liu, Ma, Jiang, and Wang]{mvag-fl}
Jingyu Zhou, Min Liu, Yunfeng Ma, Shuai Jiang, and Yaonan Wang.
\newblock Multi-view attention guided feature learning for unsupervised surface defect detection.
\newblock \emph{IEEE/ASME Transactions on Mechatronics}, 30\penalty0 (4):\penalty0 2844--2852, 2025.

\bibitem[Zhou et~al.(2026)Zhou, Ma, Jiang, Wang, and Liu]{cvdl}
Jingyu Zhou, Yunfeng Ma, Shuai Jiang, Yaonan Wang, and Min Liu.
\newblock Cross-view dynamic learning-based multi-class industrial anomaly detection.
\newblock \emph{IEEE Transactions on Circuits and Systems for Video Technology}, 2026.

\bibitem[Zhou et~al.(2023)Zhou, Li, Jiang, Wang, Zhou, Zhang, and Zhao]{pad}
Qiang Zhou, Weize Li, Lihan Jiang, Guoliang Wang, Guyue Zhou, Shanghang Zhang, and Hao Zhao.
\newblock Pad: A dataset and benchmark for pose-agnostic anomaly detection.
\newblock \emph{Advances in Neural Information Processing Systems}, 36:\penalty0 44558--44571, 2023.

\end{thebibliography}
}

\clearpage
\maketitlesupplementary
\appendix

\setcounter{table}{0}
\setcounter{figure}{0}
\setcounter{equation}{0}
\renewcommand{\theequation}{S\arabic{equation}}
\renewcommand{\thetable}{S\arabic{table}}
\renewcommand{\thefigure}{S\arabic{figure}}
\renewcommand{\theHequation}{supp.\arabic{equation}}
\renewcommand{\theHtable}{supp.\arabic{table}}
\renewcommand{\theHfigure}{supp.\arabic{figure}}
\newlength{\refsetwidth}
\section*{Overview}

This supplementary material presents the following sections to complement the main manuscript:

\vspace{1em}
\begingroup
\begin{itemize}[
    label=---,
    leftmargin=2em,
    itemindent=1em,
    labelsep=0.5em
]
    \item \textbf{Sec.~\ref{sec:more theoretical analysis}}
    discusses our motivation theoretically.
    \vspace{1em}
    \item \textbf{Sec.~\ref{sec:more implementation details}}
    provides more implementation details.
    \vspace{1em}
    \item \textbf{Sec.~\ref{sec:more ablation studies}}
    reports additional ablation results.
    \vspace{1em}
    \item \textbf{Sec.~\ref{sec:more reference settings}}
    reports results of more reference settings.
    \vspace{1em}
    \item \textbf{Sec.~\ref{sec:more experimental results}}
    presents additional experimental results.
    \vspace{1em}
    \item \textbf{Sec.~\ref{sec:more visualization results}}
    presents additional visualization results.
    \vspace{1em}
    \item \textbf{Sec.~\ref{sec:efficiency comparisons}}
    presents efficiency comparisons.
    \vspace{1em}
    \item \textbf{Sec.~\ref{sec:failure case analysis}}
    analyzes some failure cases.
    
\end{itemize}
\endgroup

\section{Additional Mechanism Analysis}
\label{sec:more theoretical analysis}

In this section, we rethink the essence of reconstruction-based AD mechanism, conducting a deeper analysis of the data and view dependencies in existing multi-view AD and pose-agnostic AD paradigms. Then we explain how our proposed Cross-view Normal Support (CNS) correspondingly addresses these dependencies and being fully exploited throughout the entire reconstruction pipeline. We further analyze the relative work PADFormer~\cite{padformer} for a deeper comparison.

\subsection{Reformulation of Reconstruction}

We reformulate the reconstruction-based AD paradigm as a process of distribution modeling followed by conditional sampling, which can be divided into three connected stages: normality modeling, query-conditioned sampling, and discrepancy assessment.

\textbf{Normality modeling.}
Let $x_n$ denote the normal training observations, and let $y_n=\phi(x_n)$ denote their reconstruction targets in image or feature space, where $\phi$ is the representation encoder. We conceptually describe the normality learned from these observations in a distribution form:
\begin{equation}
y_n\longmapsto \mathcal P_\theta,
\qquad
y^0\sim \mathcal P_\theta,
\label{eq:prelim_normality}
\end{equation}
where $\longmapsto$ denotes learning the normality distribution $\mathcal{P}_\theta$ from $y_n$, and $\sim$ denotes sampling from this distribution to obtain the reconstruction $y^0$. The distribution $\mathcal P_\theta$ describes normal structures, appearances, and their variation across observations. This notation also encompasses normality implicitly encoded by reconstruction networks, without requiring explicit density estimation.

\textbf{Query-conditioned sampling.}
At inference, the query $x_q$ supplies conditions for recovering its compatible normal counterpart $\bar y_q$ from the learned distribution $\mathcal P_\theta$:
\begin{equation}
\begin{aligned}
c_q
=
\mathcal E_\theta(x_q),
\qquad
\bar y_q
&\sim
\mathcal P_\theta(\,\cdot\mid c_q),
\end{aligned}
\label{eq:prelim_reconstruction}
\end{equation}
where the learnable $\mathcal E_\theta$ extracts the input normal condition $c_q$, such as appearance, structure, or inspection geometry, while suppressing potential anomaly patterns. The reconstructed $\bar y_q$ can be denoted as a conditional sampling from the learned normal distribution. 

\textbf{Discrepancy assessment.}
As denoted in Main Eq.~\ref{eq:prelim_score}, the final detection stage compares the query with its reconstructed counterpart, obtaining their discrepancies as the anomaly map. The detection performance depends on both normality modeling and conditional sampling. Incomplete modeling can omit legitimate content, while inaccurate conditioning can produce mismatched geometry or appearance. Both can result in unexpected discrepancies in normal regions rather than genuine anomalous query content, weakening the detection performance.

\subsection{Existing Paradigms}

\textbf{Multi-view AD paradigm.}
Typical multi-view AD methods~\cite{immoe,cvdl,mvag-fl} with joint-view learning relate observations acquired under a predefined view configuration. Let $\mathbf V=\{v_1,\ldots,v_N\}$ denote the $N$ fixed views, and let $\mathbf X=(x^1,\ldots,x^N)$ and $\mathbf Y=(y^1,\ldots,y^N)$ collect the corresponding samples and their extracted features, where $y^i=\phi(x^i)$. Their view-indexed normality can be conceptually characterized by
\begin{equation}
\mathbf Y\longmapsto \mathcal P_\theta^{\mathrm{MV}},
\qquad
\mathbf Y^0
\sim
\mathcal P_\theta^{\mathrm{MV}}(\,\cdot\mid\mathbf V),
\label{eq:prelim_joint}
\end{equation}
where $\mathbf Y^0$ is a group of normal representations and $\mathcal P_\theta^{\mathrm{MV}}$ denotes their modeled joint distribution. This formulation includes normal characteristics at individual viewpoints and their dependencies across the predefined view set.

For reconstruction-based implementations, the query group $\mathbf Y_q=(y_q^1,\ldots,y_q^N)$ provides target-view features and aggregated cross-view information:
\begin{equation}
\begin{aligned}
c_q^i
&=
\mathcal E_\theta(y_q^i,\mathbf Y_q\mid\mathbf V),
\\
\bar y_q^i
&\sim
\mathcal P_\theta^{\mathrm{MV}}(\,\cdot\mid c_q^i),
\qquad i\in\{1,\ldots,N\},
\end{aligned}
\label{eq:prelim_feature}
\end{equation}
where $c_q^i$ is the normal condition that $\mathcal E_\theta$ extracts from the aggregated query features for the target view $v_i$.

However, when the anomaly cue is visible only in the target view $v_i$, normal manifestations from other views may dilute such anomaly evidence in the aggregated $\mathbf Y_q$, making it harder to distinguish from ordinary cross-view variation.

\textbf{Pose-agnostic AD paradigm.}
Representative 3D-based methods~\cite{splatpose,splatpose+} fit an explicit normal representation from abundant $M$ pairs of multi-view images and their associated camera parameters:
\begin{equation}
\bigl(\{x_n^j\}_{j=1}^{M},\,\{\pi_j\}_{j=1}^{M}\bigr)
\longmapsto \mathcal P_\theta^{\mathrm{3D}},
\label{eq:prelim_pad}
\end{equation}
where each normal image $x_n^j$ provides appearance observations, and the corresponding camera parameters $\pi_j$ relate those observations to a common 3D coordinate frame. For image-level reconstruction, $\phi$ is the identity map, so the reconstruction target for each normal observation is $y_n^j=\phi(x_n^j)=x_n^j$.

At inference, the query $x_q$ need not coincide with a training view. Its estimated pose $\bar{\pi}_q$ provides the geometric condition for rendering a normal counterpart:
\begin{equation}
c_q=\bar{\pi}_q=\mathcal E_\theta(x_q),
\qquad
\bar y_q\sim\mathcal P_\theta^{\mathrm{3D}}(\,\cdot\mid c_q),
\label{eq:prelim_3d_sampling}
\end{equation}
where the estimator $\mathcal E_\theta$ localizes the query in the fitted scene coordinate frame, and $\bar y_q$ denotes the normal image rendered from that pose.

Since $c_q$ encodes only the geometric value, slight estimation errors can displace normal structures in the rendered counterpart and produce spurious anomaly responses. And estimated pose alone cannot account for the view-induced changes in illumination or occlusions.

\textbf{Data and view dependencies.}
In addition to the unique challenges for each paradigm, they are also restricted by shared dependencies on abundant training data and specific view configurations as indicated in Eq.~\ref{eq:prelim_joint} and Eq.~\ref{eq:prelim_pad}. Fundamentally, both paradigms require sufficient normal observations to model the $\mathcal P_\theta$ distribution and adapt to cross-view variations at inference. And as formulated above, these two paradigms also rely on unique viewing conditions. In multi-view AD, $\mathcal P_\theta^{\mathrm{MV}}$ is tied to the predefined configuration $\mathbf V$ and can be affected by changing or missing views. In 3D-based pose-agnostic AD, the $\mathcal P_\theta^{\mathrm{3D}}$ and $\mathcal E_\theta$ are fitted with training geometric parameters $\{\pi_j\}_{j=1}^{M}$, which are hard to acquire in real-world inspection.

\begin{algorithm}[t]
\caption{CNS-Adapter Pipeline}
\label{alg:cns_adapter}
\small
\begin{algorithmic}[1]
\Require Pretrained encoder $\phi$, backbone reconstruction stages $\{f^\ell\}_{\ell=1}^{L}$, query $x_q$, normal references $\{x_k\}_{k=1}^{K}$, normal statistics $(q_{95},q_{50})$, scoring weight $\lambda$, candidate threshold $m$
\Ensure Anomaly map $S_q$
\Statex \textbf{Stage 1: Feature Extraction}
\State $z_q\gets\phi(x_q)$, \ $R\gets[\phi(x_1);\ldots;\phi(x_K)]$
\State initialize reconstruction state $H$ from $z_q$
\Statex \textbf{Stage 2: CNS-Guided Reconstruction}
\For{each stage $\ell=1\ldots L$}
  \State $H_\ell\gets f^\ell(H_{\ell-1})$ 
  \State $\mathcal S_\ell\gets\textsc{CNS}(z_q^\ell,R^\ell)$
  \State $C_\ell\gets\textsc{CorrAnchor}(H,\mathcal S)$
  \State $I_\ell\gets\textsc{IdenAnchor}(H,\mathcal S)$
  \State $H_\ell\gets H_\ell+C_\ell+I_\ell$, \ $\bar z_q^\ell\gets H_\ell$
\EndFor
\Statex \textbf{Stage 3: Dual-Source Anomaly Scoring}
\State $S_q\gets\textsc{DSAS}(z_q,\bar z_q,R)$
\Statex \Gen{for generative backbone $x_q,\bar x_q\Longrightarrow z_q,\bar z_q$}
\State \Return $S_q$
\Statex
\Function{CNS}{$z,R$} \Comment{Cross-view Normal Support}
  \State $j_{ik}\gets\arg\max_j\cos(z_i,r_{kj})$, \ $s_{ik}\gets\cos(z_i,r_{kj_{ik}})$
  \State $\tilde i_{ik}\gets\arg\max_{i'}\cos(r_{kj_{ik}},z_{i'})$
  \State $\mathcal K_i\gets\{k\mid\tilde i_{ik}\in\mathcal N(i)\}$ 
  \State $w_{ik}\gets\operatorname{softmax}_{k\in\mathcal K_i}(\tilde s_{ik})$, \ $w_{ik}\gets0$ for $k\notin\mathcal K_i$
  \State \Return $\mathcal S=(R,z,\mathcal A)$, \ $\mathcal A=\{(\mathcal K_i,w_{ik})\}_{i=1}^{N}$
\EndFunction
\Function{CorrAnchor}{$H,\mathcal S$} \Comment{Correspondence Anchor}
  \State $C_{\mathrm{loc},i}\gets\sum_{k}w_{ik}\operatorname{Attn}_{\mathrm{loc}}(h_i,R_{k,\mathcal N(j_{ik})})$
  \State $B_{i,(k,j)}\gets[s_{ik}]_+\frac{w_{ik}}{\max_{k'}w_{ik'}}\,\mathbb I[j\in\mathcal N(j_{ik})]$
  \State $C_{\mathrm{glb}}\gets\operatorname{Attn}_{\mathrm{ref}}(H,R;B)$
  \State \Return $C_{\mathrm{loc}}+C_{\mathrm{glb}}$
\EndFunction
\Function{IdenAnchor}{$H,\mathcal S$} \Comment{Identity Anchor}
  \State $d_i^{\mathrm N}\gets1-\sum_k w_{ik}[s_{ik}]_+$
  \State $\gamma_i\gets\exp\bigl(-[d_i^{\mathrm N}-q_{95}]_+/(q_{95}-q_{50})\bigr)$
  \State \Return $\gamma\odot\operatorname{Attn}_{\mathrm{self}}(H;\gamma)$
\EndFunction
\Function{DSAS}{$z,\bar z,R$} \Comment{Dual-Source Anomaly Scoring}
  \State $j_{ik}\gets\arg\max_j\cos(\bar z_i^1,r_{kj}^1)$
  \State $\delta_{ik}\gets\operatorname{median}_{i'\in\mathcal N(i)}(j_{i'k}-i')$
  \State $n_{ik}\gets\bigl|\{i'\in\mathcal N(i):\|j_{i'k}-i'-\delta_{ik}\|_\infty\le1\}\bigr|$
  \State $\mathcal C_i(m)\gets\bigcup_{k:\,n_{ik}\ge m}\mathcal N(i+\delta_{ik})$
  \For{each stage $\ell$}
    \State $s_{\mathrm{rec}}(i)\gets1-\cos(z_i^\ell,\bar z_i^\ell)$
    \State $s_{\mathrm{ref}}(i)\gets\min_{(k,j)\in\mathcal C_i(m)}\bigl[1-\cos(z_i^\ell,r_{kj}^\ell)\bigr]$
    \State $s^\ell(i)\gets\min\bigl(s_{\mathrm{rec}}(i),\lambda s_{\mathrm{ref}}(i)\bigr)$
  \EndFor
  \State \Return $\operatorname{Upsample}(\operatorname{Mean}_\ell\, s^\ell)$
\EndFunction
\end{algorithmic}
\end{algorithm}

\subsection{CNS Implementation}

To address these issues, we propose Cross-view Normal Support (CNS) and corresponding CNS-Adapter for reconstruction-based AD. The detailed overall pipeline is illustrated in Algorithm~\ref{alg:cns_adapter}. Our method does not require grouped inputs or corresponding camera parameters, it process each query separately with the selected fixed references. We further analyze our implementation within the reformulated reconstruction stages as follows.

\textbf{CNS-style normality modeling.}
We shift the focus from learning the intrinsic normality within multi-view training samples to establishing normal-supported query-reference associations. Given a small set of normal references across views, let $R$ collect their feature representations and $z_q$ denote the query features. As defined in Main Eq.~\ref{eq:cns}, CNS is represented by $\mathcal S=(R,z_q,\mathcal A)$, where $\mathcal A$ identifies spatially consistent query-reference matches and weights their reliability. In the distributional notation introduced above, we express such reference-supported normality as
\begin{equation}
y^0 \sim \mathcal P_\theta^{\mathrm{CNS}}(\,\cdot\mid\mathcal S).
\label{eq:anyview_normality}
\end{equation}
The same reference set can thus adaptively provide different normal evidence for different queries. And since the associations are established directly from visual features of query and references, they require neither prescribed view configurations nor explicit camera parameters.

\textbf{CNS-guided conditioning.}
The coupled attention anchors are designed to utilize these bidirectional CNS associations during reconstruction, selecting normal evidence from both the relevant reference content and details of the query itself. We express the resulting CNS-guided conditional sampling as
\begin{equation}
\begin{aligned}
c_q^{\mathrm{CNS}} &= \mathcal E_\theta(z_q,R\mid\mathcal S),\\
\bar y_q &\sim \mathcal P_\theta^{\mathrm{CNS}}
    (\,\cdot\mid c_q^{\mathrm{CNS}},\mathcal S).
\end{aligned}
\label{eq:anyview_sampling}
\end{equation}
Rather than estimated geometry or joint-view aggregation, $c_q^{\mathrm{CNS}}$ combines the supported content from both references and specific queries into a more comprehensive condition. It better limits the influence of potential anomaly patterns while preserving the normal appearance of the inspected instance, enabling a more faithful reconstruction.

\textbf{CNS-complemented assessment.}
Compared with the typical discrepancy between query and reconstructed counterpart, the designed dual-source anomaly scoring (DSAS) head complements it with matched references, further extending CNS guidance into the final assessment stage. As formulated in Main Eq.~\ref{eq:dual_source_fusion}, the original query features are compared with both the reconstruction and the selected reference candidates. The additional reference source can thus suppress a spurious reconstruction response to compensate for possible reconstruction errors. 

\subsection{Comparison with PADFormer}

Recent work PADFormer~\cite{padformer} shares a similar mechanism with our proposed CNS-Adapter, both of which utilize sparse normal references to guide the reconstruction AD paradigm. However, there are many distinctive advantages and innovations in our CNS-Adapter compared to PADFormer.

\textbf{Training budgets.}
The reported few-shot settings in PADFormer specify how many references are supplied for a test query at inference, while it is still trained on the complete training set of original datasets. We follow previous related work~\cite{wavelet,foundad} to restrict our scarce-data protocol to the available training samples and also select all references from this training budget, which is more challenging and suitable for real-world detection scenarios.

\textbf{Reference usage.}
PADFormer learns an affine transformation to align query tokens with references and then computes their patch similarity for selection. We propose coupled attention anchors to establish and apply the more robust CNS. They achieve more adaptive and strict bidirectional associations to integrate query and references into a comprehensive normal evidence. This enables more reliable normal evidence retrieval under viewpoint variation, reducing the influence of mismatched references and potentially anomalous query content on reconstruction.

\textbf{Reconstruction strategy.}
PADFormer repeatedly reconstructs the query under different random masks and averages the resulting discrepancy maps as the final output. Our CNS-Adapter, instead, proposes dual-source anomaly scoring (DSAS) to compare the query with both its reconstructed counterpart and selected reference regions under CNS guidance. It provides a more efficient solution for anomaly assessment that reduces potential false positives to compensate for reconstruction errors.

\textbf{Application scalability.}
PADFormer is based on the ViT reconstruction architecture and designed for pose-agnostic AD setting, leaving open how it performs in multi-view AD task with a fixed camera configuration. In contrast, we evaluate CNS-Adapter in both multi-view and pose-agnostic AD settings and integrate it as a plug-in across multiple backbones, demonstrating it as a universal solution for reconstruction-based cross-view AD task.

As the implementation of PADFormer is not publicly available, a direct quantitative comparison under our evaluation protocol is currently infeasible. But our extensive experiments across different datasets and backbones have verified our effectiveness and versatility.

\section{More Implementation Details}
\label{sec:more implementation details}
We follow the multi-class-one-model setting in all experiments. Each input is processed independently, without camera pose information or grouped samples under specific configurations. Our trainable attention anchors are inserted into the mid-stages of backbones, while fixed dual-source anomaly scoring head is attached at the end. More details of our CNS-Adapter implementation are as follows, including the difference of backbones, training data protocols and parameter details. All experiments are conducted on a single 32G RTX 5090 GPU.

\subsection{Multi-view AD Task}
\textbf{Vision backbones.}
We adopt four baselines from different vision backbones, all of which follow the same feature-level reconstruction paradigm as existing multi-view AD methods. Dinomaly2~\cite{dinomaly2} and INP-Former~\cite{inpformer} reconstruct frozen DINOv2-R ViT-B/14 features with transformer decoders. MambaAD~\cite{mambaad} and RD++~\cite{rd++} reconstruct frozen ResNet34 and WideResNet50 features with Mamba and CNN decoders, respectively. Across all four backbones, we match query and reference patches using frozen encoder features, sending to the integrated adapters that follow each decoder block in MambaAD, INP-Former, and Dinomaly2. In RD++, however, the extracted features at coarse stages suffer from low quality and may hinder the reference-query correspondences. We therefore insert CNS-Adapter only after each of its six bottleneck blocks at $64\times64$ resolution stage. Our trainable coupled anchors are trained with the original trainable parts of these backbones from scratch, retaining their optimizer, loss, and evaluation protocol, with $448\times448$ resizing and a $392\times392$ center crop for the ViT backbones, and $256\times256$ inputs for MambaAD and RD++. 
For these vision backbones, the mid-stage reconstruction state $H_\ell$ is equal to the intermediate reconstructed query feature $\bar z_q^\ell$ produced by each decoder block.

\begin{table*}[t]
\centering
\caption{\textbf{Additional component ablations} on MAD\_sim ~\cite{pad} (10\%, FLUX.2-klein) and Real-IAD ~\cite{realiad} (1-shot, MambaAD).}
\label{tab:component_ablation}
\settowidth{\refsetwidth}{w/\&w/o synt}
\resizebox{\textwidth}{!}{%
\begin{tabular}{p{\refsetwidth}|cccc|ccc|ccc|cccc|ccc}
\hline\hline
\multirow{3}{*}{Setting}
& \multicolumn{7}{c|}{MAD\_sim (10\%)}
& \multicolumn{10}{c}{Real-IAD (1-shot)} \\
\cline{2-18}
& \multicolumn{4}{c|}{Pixel-level} & \multicolumn{3}{c|}{Image-level}
& \multicolumn{3}{c|}{Object-level} & \multicolumn{4}{c|}{Pixel-level} & \multicolumn{3}{c}{Image-level} \\
\cline{2-18}
& AUROC & AP & F1-max & AUPRO & AUROC & AP & F1-max
& AUROC & AP & F1-max & AUROC & AP & F1-max & AUPRO & AUROC & AP & F1-max \\
\hline
w/o $\mathcal{K}_i$ & 91.7 & 13.0 & 20.1 & 83.2 & 69.6 & 94.3 & 93.9 & 80.1 & 89.9 & 84.3 & 97.6 & 27.5 & 34.3 & 87.6 & 78.3 & 76.5 & 70.4 \\
w/o $C_\text{glb}$ & 90.5 & 8.7 & 14.8 & 80.4 & 65.2 & 93.5 & 94.0 & 80.2 & 89.8 & 85.5 & 97.5 & 27.5 & 34.1 & 87.9 & 79.0 & 77.0 & 71.5 \\
w/o $C_\text{loc}$ & 92.3 & 14.1 & 21.6 & 84.1 & 70.2 & 94.6 & 94.1 & 76.9 & 87.6 & 85.0 & 97.4 & 25.1 & 31.9 & 87.3 & 77.1 & 74.4 & 70.7 \\
w/o $B$ & 92.2 & 13.4 & 20.8 & 83.8 & 69.6 & 94.4 & 94.1 & 80.5 & 89.7 & 85.9 & 97.5 & 27.1 & 33.9 & 88.1 & 79.2 & 77.0 & 71.7 \\
w/o $\gamma$ & 92.0 & 13.5 & 20.5 & 82.4 & 70.3 & 94.4 & 94.1 & 80.3 & 89.4 & 85.2 & 97.5 & 26.3 & 33.5 & 87.5 & 78.5 & 75.3 & 71.2 \\
w/o $q_{95}/q_{50}$ & 92.3 & 13.0 & 20.4 & 83.3 & 69.5 & 94.3 & 94.1 & 80.3 & 89.8 & 85.6 & 97.5 & 27.7 & 34.4 & 87.9 & 79.1 & 77.1 & 71.6 \\
\hline
Ours & 92.4 & 13.6 & 21.3 & 83.7 & 70.6 & 94.6 & 94.1 & 80.7 & 90.1 & 85.7 & 97.6 & 27.8 & 34.4 & 88.0 & 79.2 & 77.2 & 71.7 \\
\hline\hline
\end{tabular}}
\end{table*}

\begin{table*}[t]
\centering
\caption{\textbf{Hyperparameter ablations} on MAD\_sim ~\cite{pad} (10\%, FLUX.2-klein) and Real-IAD ~\cite{realiad} (1-shot, MambaAD). Our default implementation is set as $m=6$, with $\lambda=2$ on MAD\_sim and $\lambda=1$ on Real-IAD.}
\label{tab:hparam_ablation}
\settowidth{\refsetwidth}{w/\&w/o synt}
\resizebox{\textwidth}{!}{%
\begin{tabular}{p{\refsetwidth}|cccc|ccc|ccc|cccc|ccc}
\hline\hline
\multirow{3}{*}{Setting}
& \multicolumn{7}{c|}{MAD\_sim (10\%)}
& \multicolumn{10}{c}{Real-IAD (1-shot)} \\
\cline{2-18}
& \multicolumn{4}{c|}{Pixel-level} & \multicolumn{3}{c|}{Image-level}
& \multicolumn{3}{c|}{Object-level} & \multicolumn{4}{c|}{Pixel-level} & \multicolumn{3}{c}{Image-level} \\
\cline{2-18}
& AUROC & AP & F1-max & AUPRO & AUROC & AP & F1-max
& AUROC & AP & F1-max & AUROC & AP & F1-max & AUPRO & AUROC & AP & F1-max \\
\hline
$m=0$ & 92.3 & 14.0 & 21.6 & 83.7 & 72.0 & 94.9 & 94.1 & 81.6 & 90.9 & 86.1 & 97.5 & 28.8 & 35.3 & 88.4 & 80.0 & 78.5 & 72.4 \\
$m=1$ & 92.5 & 14.1 & 21.8 & 83.7 & 72.2 & 95.0 & 94.1 & 81.8 & 90.9 & 86.1 & 97.6 & 29.0 & 35.4 & 88.4 & 80.0 & 78.5 & 72.4 \\
$m=2$ & 92.6 & 14.1 & 21.9 & 83.7 & 72.3 & 95.0 & 94.2 & 81.8 & 90.9 & 86.1 & 97.6 & 29.0 & 35.4 & 88.4 & 80.1 & 78.5 & 72.4 \\
$m=3$ & 92.6 & 14.0 & 21.9 & 83.7 & 71.9 & 94.9 & 94.2 & 81.8 & 90.9 & 86.1 & 97.6 & 29.0 & 35.3 & 88.4 & 80.1 & 78.4 & 72.4 \\
$m=4$ & 92.5 & 13.9 & 21.8 & 83.7 & 71.8 & 94.9 & 94.1 & 81.7 & 90.8 & 86.1 & 97.6 & 28.9 & 35.3 & 88.3 & 80.0 & 78.3 & 72.3 \\
$m=5$ & 92.5 & 13.8 & 21.5 & 83.7 & 71.2 & 94.8 & 94.2 & 81.3 & 90.5 & 85.9 & 97.6 & 28.6 & 35.1 & 88.2 & 79.7 & 77.9 & 72.1 \\
$m=6$ & 92.4 & 13.6 & 21.3 & 83.7 & 70.6 & 94.6 & 94.1 & 80.7 & 90.1 & 85.7 & 97.6 & 27.8 & 34.4 & 88.0 & 79.2 & 77.2 & 71.7 \\
$m=7$ & 92.3 & 13.6 & 21.2 & 83.7 & 70.5 & 94.6 & 94.1 & 79.4 & 89.2 & 85.5 & 97.5 & 26.3 & 33.0 & 87.8 & 78.1 & 75.8 & 71.2 \\
$m=8$ & 92.2 & 13.7 & 21.2 & 83.7 & 70.0 & 94.5 & 94.1 & 78.3 & 88.3 & 85.4 & 97.3 & 24.6 & 31.1 & 87.2 & 76.8 & 74.2 & 70.5 \\
\hline
$\lambda=0.5$ & -- & -- & -- & -- & -- & -- & -- & 70.4 & 81.2 & 84.5 & 96.9 & 17.3 & 26.5 & 84.9 & 72.5 & 64.9 & 68.5 \\
$\lambda=1$ & 92.3 & 12.8 & 20.5 & 83.5 & 69.4 & 94.3 & 94.1 & 80.7 & 90.1 & 85.7 & 97.6 & 27.8 & 34.4 & 88.0 & 79.2 & 77.2 & 71.7 \\
$\lambda=2$ & 92.4 & 13.6 & 21.3 & 83.7 & 70.6 & 94.6 & 94.1 & 81.4 & 90.8 & 86.1 & 97.3 & 28.0 & 34.1 & 87.8 & 78.8 & 77.4 & 71.6 \\
$\lambda=4$ & 92.4 & 13.8 & 21.5 & 83.8 & 70.6 & 94.6 & 94.2 & -- & -- & -- & -- & -- & -- & -- & -- & -- & -- \\
\hline\hline
\end{tabular}}
\vspace{-2mm}
\end{table*}

\begin{table*}[t]
\centering
\caption{\textbf{Effect of synthetic anomaly training strategy} on MAD\_sim ~\cite{pad} (10\%, FLUX.2-klein) and Real-IAD ~\cite{realiad} (1-shot, Dinomaly2). The first row represents results of backbone with synthetic anomaly training (w/ synt). The third row represents results of CNS-Adapter on MAD\_sim with synthetic anomaly training (w/ synt) and results on Real-IAD without synthetic anomaly training (w/o synt). Our default CNS-Adapter implementation results are shown in the last row, which conversely set w/o synt on MAD\_sim and w/ synt on Real-IAD.}
\label{tab:synthetic_anomaly}
\settowidth{\refsetwidth}{w/\&w/o synt}
\resizebox{\textwidth}{!}{%
\begin{tabular}{p{\refsetwidth}|cccc|ccc|ccc|cccc|ccc}
\hline\hline
\multirow{3}{*}{Strategy}
& \multicolumn{7}{c|}{MAD\_sim (10\%)}
& \multicolumn{10}{c}{Real-IAD (1-shot)} \\
\cline{2-18}
& \multicolumn{4}{c|}{Pixel-level} & \multicolumn{3}{c|}{Image-level}
& \multicolumn{3}{c|}{Object-level} & \multicolumn{4}{c|}{Pixel-level} & \multicolumn{3}{c}{Image-level} \\
\cline{2-18}
& AUROC & AP & F1-max & AUPRO & AUROC & AP & F1-max
& AUROC & AP & F1-max & AUROC & AP & F1-max & AUPRO & AUROC & AP & F1-max \\
\hline
w/ synt & - & - & - & - & - & - & - & 87.0 & 93.4 & 88.5 & 98.4 & 40.3 & 45.0 & 94.3 & 85.0 & 82.4 & 76.4 \\
backbone & - & - & - & - & - & - & - & 86.6 & 93.1 & 87.9 & 98.5 & 43.4 & 47.4 & 94.5 & 85.2 & 82.5 & 76.3 \\
\hline
w/\&w/o synt & 92.5 & 13.4 & 21.0 & 83.8 & 69.0 & 94.2 & 94.1 & 87.4 & 93.6 & 88.2 & 98.5 & 43.0 & 47.5 & 94.4 & 85.3 & 82.8 & 76.2 \\
+Ours & 92.4 & 13.6 & 21.3 & 83.7 & 70.6 & 94.6 & 94.1 & 88.5 & 94.2 & 88.9 & 98.5 & 41.5 & 46.1 & 94.6 & 86.0 & 83.4 & 76.9 \\
\hline\hline
\end{tabular}}
\end{table*}

\begin{table*}[t]
\centering
\caption{\textbf{Effect of reference count} on MAD\_sim ~\cite{pad} (10\%, FLUX.2-klein) and M2AD ~\cite{m2ad} (1-shot, Dinomaly2). Our default implementation is set as 5-references.}
\label{tab:reference_number}
\settowidth{\refsetwidth}{w/\&w/o synt}
\resizebox{\textwidth}{!}{%
\begin{tabular}{p{\refsetwidth}|cccc|ccc|ccc|cccc|ccc}
\hline\hline
\multirow{3}{*}{Ref-Set}
& \multicolumn{7}{c|}{MAD\_sim (10\%)}
& \multicolumn{10}{c}{M2AD (1-shot)} \\
\cline{2-18}
& \multicolumn{4}{c|}{Pixel-level} & \multicolumn{3}{c|}{Image-level}
& \multicolumn{3}{c|}{Object-level} & \multicolumn{4}{c|}{Pixel-level} & \multicolumn{3}{c}{Image-level} \\
\cline{2-18}
& AUROC & AP & F1-max & AUPRO & AUROC & AP & F1-max
& AUROC & AP & F1-max & AUROC & AP & F1-max & AUPRO & AUROC & AP & F1-max \\
\hline
3-refs & 92.4 & 13.6 & 21.0 & 83.7 & 68.6 & 94.1 & 94.1 & 79.9 & 90.8 & 89.4 & 95.4 & 16.4 & 24.6 & 83.8 & 68.8 & 77.1 & 77.1 \\
4-refs & 92.2 & 13.3 & 20.9 & 83.5 & 69.2 & 94.2 & 94.1 & 80.0 & 90.9 & 89.2 & 95.3 & 15.9 & 24.0 & 83.5 & 68.2 & 76.6 & 76.9 \\
5-refs & 92.4 & 13.6 & 21.3 & 83.7 & 70.6 & 94.6 & 94.1 & 80.3 & 91.0 & 89.5 & 95.3 & 16.0 & 24.3 & 83.5 & 68.8 & 77.0 & 77.0 \\
6-refs & 92.1 & 12.6 & 20.0 & 83.7 & 69.7 & 94.5 & 94.1 & 80.4 & 91.5 & 89.0 & 95.3 & 16.3 & 24.6 & 83.4 & 68.3 & 77.0 & 76.8 \\
7-refs & 91.6 & 11.4 & 18.5 & 82.7 & 67.9 & 94.1 & 94.1 & 80.0 & 91.0 & 89.5 & 95.2 & 13.8 & 21.8 & 83.1 & 67.4 & 75.3 & 77.0 \\
\hline\hline
\end{tabular}}
\vspace{-2mm}
\end{table*}

\begin{table*}[t]
\centering
\caption{\textbf{Effect of reference selection and training strategies} on MAD\_sim ~\cite{pad} (20\%, FLUX.2-klein) and M2AD ~\cite{m2ad} (4-shot, Dinomaly2). The first two rows choose random or neighboring references for CNS-Adapter. The within-view and cross-view rows use a single corresponding training stage. Our default implementation combines the two stages and uses evenly distributed references.}
\label{tab:reference_setting}
\settowidth{\refsetwidth}{w/\&w/o synt}
\resizebox{\textwidth}{!}{%
\begin{tabular}{p{\refsetwidth}|cccc|ccc|ccc|cccc|ccc}
\hline\hline
\multirow{3}{*}{Ref-Set}
& \multicolumn{7}{c|}{MAD\_sim (20\%)}
& \multicolumn{10}{c}{M2AD (4-shot)} \\
\cline{2-18}
& \multicolumn{4}{c|}{Pixel-level} & \multicolumn{3}{c|}{Image-level}
& \multicolumn{3}{c|}{Object-level} & \multicolumn{4}{c|}{Pixel-level} & \multicolumn{3}{c}{Image-level} \\
\cline{2-18}
& AUROC & AP & F1-max & AUPRO & AUROC & AP & F1-max
& AUROC & AP & F1-max & AUROC & AP & F1-max & AUPRO & AUROC & AP & F1-max \\
\hline
random-ref & 93.6 & 14.7 & 23.0 & 85.6 & 71.1 & 94.2 & 94.3 & 88.7 & 95.5 & 91.8 & 96.1 & 24.7 & 33.5 & 86.7 & 78.3 & 85.4 & 79.0 \\
neighbor-ref & 93.3 & 14.0 & 22.3 & 85.5 & 72.0 & 94.5 & 94.3 & 88.8 & 95.5 & 91.1 & 96.1 & 24.3 & 33.2 & 86.7 & 77.8 & 84.9 & 79.0 \\
cross-view & 93.5 & 14.8 & 23.0 & 85.2 & 71.3 & 94.3 & 94.3 & 87.6 & 95.1 & 90.6 & 96.1 & 24.7 & 33.4 & 86.4 & 77.4 & 84.6 & 78.9 \\
within-view & 89.7 & 4.6 & 8.0 & 75.8 & 56.0 & 91.3 & 94.0 & 88.2 & 95.2 & 90.9 & 96.2 & 21.3 & 29.9 & 86.2 & 74.0 & 81.4 & 77.9 \\
ours & 93.3 & 15.0 & 23.4 & 84.9 & 70.9 & 94.3 & 94.3 & 88.9 & 95.6 & 91.5 & 96.2 & 24.8 & 33.7 & 86.8 & 78.5 & 85.4 & 79.2 \\
\hline\hline
\end{tabular}}
\end{table*}

\begin{table*}[t]
\centering
\captionsetup{skip=3pt}
\caption{\textbf{Additional quantitative results on MAD\_sim}~\cite{pad} \textbf{and PIAD\_synt}~\cite{piad} under 10\% and 20\% sparse-view settings. The best in \textbf{bold} and the second-highest is \underline{underlined}, while \textcolor{purple}{$\uparrow$} indicate gains.}
\label{tab:poseagnosticad_more}

\newcommand{\padgain}[1]{\textsuperscript{\textcolor{purple}{#1\ensuremath{\uparrow}}}}
\setlength{\tabcolsep}{3pt}

\resizebox{0.85\linewidth}{!}{%
\begin{tabular}{l|ccc|ccc|ccc|ccc}
\hline\hline
\multirow{2}{*}{Method}
& \multicolumn{3}{c|}{MAD\_sim (10\%)}
& \multicolumn{3}{c|}{MAD\_sim (20\%)}
& \multicolumn{3}{c|}{PIAD\_synt (10\%)}
& \multicolumn{3}{c}{PIAD\_synt (20\%)} \\
\cline{2-13}
& P-AP & P-F1 & I-F1
& P-AP & P-F1 & I-F1
& P-AP & P-F1 & I-F1
& P-AP & P-F1 & I-F1 \\
\hline
OmniposeAD~\cite{pad}
& -- & -- & --
& -- & -- & --
& -- & -- & --
& -- & -- & -- \\
SplatPose~\cite{splatpose}
& \underline{8.1} & \underline{15.3} & 91.9
& 5.7 & 11.4 & 92.1
& 17.1 & 21.9 & 93.1
& 18.5 & 23.9 & 93.6 \\
PIAD~\cite{piad}
& 7.9 & 13.9 & 93.1
& 8.1 & 14.1 & 93.4
& 18.2 & 23.5 & 93.3
& 22.1 & 27.6 & \underline{94.6} \\
DropGaussian~\cite{dropgaussian}
& -- & -- & --
& -- & -- & --
& -- & -- & --
& -- & -- & -- \\
Wave-Pose3D~\cite{wavelet}
& -- & -- & --
& -- & -- & --
& -- & -- & --
& -- & -- & -- \\
\hline
SD2.1~\cite{sd2.1}
& 3.6 & 6.8 & \underline{94.0}
& 3.6 & 6.8 & 94.0
& 12.9 & 19.4 & 92.8
& 12.9 & 19.4 & 92.8 \\
+Ours
& 6.7\padgain{3.1} & 11.8\padgain{5.0} & \textbf{94.1}\padgain{0.1}
& \underline{8.3}\padgain{4.7} & \underline{14.3}\padgain{7.5} & \underline{94.1}\padgain{0.1}
& \underline{24.3}\padgain{11.4} & \underline{30.1}\padgain{10.7} & \underline{93.8}\padgain{1.0}
& \underline{28.7}\padgain{15.8} & \underline{34.1}\padgain{14.7} & 94.3\padgain{1.5} \\
\hline
FLUX.2-klein~\cite{flux2kleinbase4b}
& 4.0 & 7.3 & \underline{94.0}
& 4.0 & 7.3 & 94.0
& 18.2 & 25.1 & 93.2
& 18.2 & 25.1 & 93.2 \\
+Ours
& \textbf{13.6}\padgain{9.6} & \textbf{21.3}\padgain{14.0} & \textbf{94.1}\padgain{0.1}
& \textbf{15.0}\padgain{11.0} & \textbf{23.4}\padgain{16.1} & \textbf{94.3}\padgain{0.3}
& \textbf{29.9}\padgain{11.7} & \textbf{35.5}\padgain{10.4} & \textbf{94.1}\padgain{0.9}
& \textbf{34.2}\padgain{16.0} & \textbf{39.7}\padgain{14.6} & \textbf{94.9}\padgain{1.7} \\
\hline\hline
\end{tabular}%
}
\vspace{-2mm}
\end{table*}

\begin{table*}[t]
\centering
\captionsetup{skip=3pt}
\caption{\textbf{Additional quantitative results on Real-IAD}~\cite{realiad} under 1-, 2-, and 4-shot settings. The best in \textbf{bold} and the second-highest is \underline{underlined}, while \textcolor{purple}{$\uparrow$} indicate gains.}
\label{tab:realiad_more}

\newcommand{\padgain}[1]{\textsuperscript{\textcolor{purple}{#1\ensuremath{\uparrow}}}}
\newcommand{\padloss}[1]{\textsuperscript{\textcolor{purple}{#1\ensuremath{\downarrow}}}}
\setlength{\tabcolsep}{3pt}

\resizebox{\linewidth}{!}{%
\begin{tabular}{l|ccccc|ccccc|ccccc}
\hline\hline
\multirow{2}{*}{Method}
& \multicolumn{5}{c|}{Real-IAD (1-shot)}
& \multicolumn{5}{c|}{Real-IAD (2-shot)}
& \multicolumn{5}{c}{Real-IAD (4-shot)} \\
\cline{2-16}
& O-AP & O-F1 & P-AP & P-F1 & I-F1
& O-AP & O-F1 & P-AP & P-F1 & I-F1
& O-AP & O-F1 & P-AP & P-F1 & I-F1 \\
\hline
MVAD~\cite{mvad}
& 82.1 & 82.2 & 12.6 & 18.1 & 64.4
& 86.1 & 84.5 & 16.7 & 22.7 & 67.8
& 89.1 & 86.4 & 23.0 & 29.5 & 70.6 \\
MATCH~\cite{match}
& 82.9 & 83.7 & 14.0 & -- & 54.4
& 87.4 & 85.3 & 17.4 & -- & 56.5
& 90.7 & 86.9 & 21.4 & -- & 59.8 \\
\hline
SubspaceAD~\cite{subspacead}
& 92.6 & \underline{88.6} & 36.3 & 41.2 & 75.4
& \underline{94.7} & 89.4 & 38.2 & 43.2 & 77.3
& \underline{95.4} & 90.3 & 39.0 & 44.0 & 78.2 \\
RAD~\cite{rad}
& 83.8 & 85.1 & 19.5 & 25.0 & 65.7
& 85.2 & 86.4 & 24.8 & 30.1 & 68.0
& 88.2 & 88.3 & 27.9 & 32.8 & 70.5 \\
FoundAD~\cite{foundad}
& 86.4 & 84.6 & 19.3 & 28.3 & 68.9
& 86.4 & 84.7 & 19.5 & 28.0 & 68.5
& 86.9 & 84.7 & 18.4 & 27.5 & 68.4 \\
\hline
RD++~\cite{rd++}
& 84.2 & 84.3 & 15.4 & 21.9 & 67.1
& 87.3 & 86.0 & 18.9 & 25.9 & 69.2
& 90.0 & 87.6 & 21.8 & 28.8 & 71.5 \\
+Ours
& 88.3\padgain{4.1} & 85.3\padgain{1.0} & 24.6\padgain{9.2} & 32.0\padgain{10.1} & 70.2\padgain{3.1}
& 90.8\padgain{3.5} & 87.3\padgain{1.3} & 28.1\padgain{9.2} & 35.1\padgain{9.2} & 72.8\padgain{3.6}
& 92.9\padgain{2.9} & 88.7\padgain{1.1} & 29.7\padgain{7.9} & 36.7\padgain{7.9} & 74.7\padgain{3.2} \\
\hline
MambaAD~\cite{mambaad}
& 86.3 & 84.8 & 17.3 & 23.1 & 68.3
& 89.9 & 86.8 & 22.6 & 28.5 & 70.9
& 91.7 & 88.3 & 26.5 & 32.9 & 73.2 \\
+Ours
& 90.1\padgain{3.8} & 85.7\padgain{0.9} & 27.8\padgain{10.5} & 34.4\padgain{11.3} & 71.7\padgain{3.4}
& 92.0\padgain{2.1} & 87.4\padgain{0.6} & 29.8\padgain{7.2} & 36.2\padgain{7.7} & 73.7\padgain{2.8}
& 93.6\padgain{1.9} & 88.6\padgain{0.3} & 30.9\padgain{4.4} & 37.4\padgain{4.5} & 75.5\padgain{2.3} \\
\hline
INP-Former~\cite{inpformer}
& 91.7 & 87.4 & 36.2 & 41.3 & 73.9
& 93.3 & 89.2 & 39.0 & 43.9 & 76.8
& 93.7 & 89.7 & 38.8 & 43.5 & 77.6 \\
+Ours
& \underline{93.7}\padgain{2.0} & 88.5\padgain{1.1} & 37.3\padgain{1.1} & 42.4\padgain{1.1} & 75.8\padgain{1.9}
& 94.3\padgain{1.0} & 89.4\padgain{0.2} & 37.4\padloss{1.6} & 42.7\padloss{1.2} & 76.9\padgain{0.1}
& 94.7\padgain{1.0} & 89.8\padgain{0.1} & 37.3\padloss{1.5} & 42.8\padloss{0.7} & 77.7\padgain{0.1} \\
\hline
Dinomaly2~\cite{dinomaly2}
& 93.1 & 87.9 & \textbf{43.4} & \textbf{47.4} & \underline{76.3}
& 94.5 & \underline{89.7} & \textbf{45.9} & \textbf{49.7} & \underline{78.5}
& 95.0 & \underline{90.5} & \textbf{46.5} & \textbf{50.0} & \underline{79.5} \\
+Ours
& \textbf{94.2}\padgain{1.1} & \textbf{88.9}\padgain{1.0} & \underline{41.5}\padloss{1.9} & \underline{46.1}\padloss{1.3} & \textbf{76.9}\padgain{0.6}
& \textbf{95.6}\padgain{1.1} & \textbf{90.5}\padgain{0.8} & \underline{44.5}\padloss{1.4} & \underline{48.8}\padloss{0.9} & \textbf{79.8}\padgain{1.3}
& \textbf{96.2}\padgain{1.2} & \textbf{91.5}\padgain{1.0} & \underline{45.2}\padloss{1.3} & \underline{49.3}\padloss{0.7} & \textbf{81.0}\padgain{1.5} \\
\hline\hline
\end{tabular}%
}
\vspace{-2mm}
\end{table*}

\begin{table*}[t]
\centering
\captionsetup{skip=3pt}
\caption{\textbf{Additional quantitative results on M2AD}~\cite{m2ad} under 1-, 2-, and 4-shot settings. The best in \textbf{bold} and the second-highest is \underline{underlined}, while \textcolor{purple}{$\uparrow$} indicate gains.}
\label{tab:m2ad_more}

\newcommand{\padgain}[1]{\textsuperscript{\textcolor{purple}{#1\ensuremath{\uparrow}}}}
\newcommand{\padloss}[1]{\textsuperscript{\textcolor{purple}{#1\ensuremath{\downarrow}}}}
\setlength{\tabcolsep}{3pt}

\resizebox{\linewidth}{!}{%
\begin{tabular}{l|ccccc|ccccc|ccccc}
\hline\hline
\multirow{2}{*}{Method}
& \multicolumn{5}{c|}{M2AD (1-shot)}
& \multicolumn{5}{c|}{M2AD (2-shot)}
& \multicolumn{5}{c}{M2AD (4-shot)} \\
\cline{2-16}
& O-AP & O-F1 & P-AP & P-F1 & I-F1
& O-AP & O-F1 & P-AP & P-F1 & I-F1
& O-AP & O-F1 & P-AP & P-F1 & I-F1 \\
\hline
MVAD~\cite{mvad}
& 78.7 & 84.8 & 1.1 & 3.2 & 75.2
& 80.5 & 85.7 & 2.0 & 5.1 & 75.5
& 82.7 & 86.1 & 3.8 & 7.9 & 76.0 \\
MATCH~\cite{match}
& 78.9 & 85.6 & 1.9 & -- & 63.7
& 84.6 & 85.9 & 3.2 & -- & 65.8
& 87.1 & 86.8 & 4.4 & -- & 67.7 \\
\hline
SubspaceAD~\cite{subspacead}
& 90.4 & 89.4 & \underline{15.8} & \underline{24.2} & 76.0
& 94.8 & 89.5 & \underline{22.9} & \underline{30.3} & 77.2
& 95.2 & 90.1 & \underline{24.0} & \underline{33.2} & \textbf{79.2} \\
RAD~\cite{rad}
& 78.3 & 86.9 & 3.7 & 8.1 & 76.2
& 85.1 & 87.3 & 8.0 & 14.8 & 76.5
& 87.9 & 87.6 & 12.0 & 19.7 & 77.4 \\
FoundAD~\cite{foundad}
& 89.4 & 88.0 & 8.7 & 16.0 & 76.8
& 91.4 & 87.6 & 10.3 & 18.6 & 76.9
& 93.1 & 89.1 & 12.6 & 22.1 & 77.2 \\
\hline
RD++~\cite{rd++}
& 78.9 & 84.9 & 1.5 & 5.6 & 75.1
& 84.7 & 86.1 & 2.5 & 6.5 & 76.2
& 84.1 & 87.2 & 3.3 & 8.0 & 76.7 \\
+Ours
& 79.8\padgain{0.9} & 85.8\padgain{0.9} & 2.4\padgain{0.9} & 6.2\padgain{0.6} & 75.8\padgain{0.7}
& 89.2\padgain{4.5} & 87.5\padgain{1.4} & 4.8\padgain{2.3} & 10.7\padgain{4.2} & 76.5\padgain{0.3}
& 88.5\padgain{4.4} & 88.1\padgain{0.9} & 6.5\padgain{3.2} & 13.0\padgain{5.0} & 77.0\padgain{0.3} \\
\hline
MambaAD~\cite{mambaad}
& 80.3 & 85.5 & 1.7 & 4.3 & 76.0
& 84.2 & 86.1 & 2.3 & 6.2 & 76.2
& 86.4 & 87.4 & 3.3 & 8.0 & 76.6 \\
+Ours
& 81.1\padgain{0.8} & 85.7\padgain{0.2} & 2.3\padgain{0.6} & 6.4\padgain{2.1} & 76.3\padgain{0.3}
& 88.7\padgain{4.5} & 86.9\padgain{0.8} & 4.4\padgain{2.1} & 10.0\padgain{3.8} & 76.2\padgain{0.0}
& 89.3\padgain{2.9} & 87.7\padgain{0.3} & 5.2\padgain{1.9} & 11.4\padgain{3.4} & 76.6\padgain{0.0} \\
\hline
INP-Former~\cite{inpformer}
& 86.1 & 88.5 & 8.4 & 15.5 & 76.4
& 90.9 & 87.2 & 9.2 & 16.9 & 76.6
& 94.4 & 89.3 & 16.9 & 26.0 & 77.9 \\
+Ours
& \textbf{92.1}\padgain{6.0} & \textbf{90.5}\padgain{2.0} & 14.6\padgain{6.2} & 22.6\padgain{7.1} & \textbf{77.9}\padgain{1.5}
& 95.0\padgain{4.1} & \underline{90.4}\padgain{3.2} & 16.7\padgain{7.5} & 26.1\padgain{9.2} & \underline{77.5}\padgain{0.9}
& 95.2\padgain{0.8} & \underline{90.3}\padgain{1.0} & 17.7\padgain{0.8} & 26.9\padgain{0.9} & \underline{78.6}\padgain{0.7} \\
\hline
Dinomaly2~\cite{dinomaly2}
& 90.0 & 89.3 & 15.3 & \underline{24.2} & 76.8
& \underline{95.2} & \underline{90.4} & 18.4 & 28.0 & 77.1
& \underline{95.3} & 89.9 & 21.2 & 30.6 & 78.1 \\
+Ours
& \underline{91.0}\padgain{1.0} & \underline{89.5}\padgain{0.2} & \textbf{16.0}\padgain{0.7} & \textbf{24.3}\padgain{0.1} & \underline{77.0}\padgain{0.2}
& \textbf{96.0}\padgain{0.8} & \textbf{91.3}\padgain{0.9} & \textbf{23.0}\padgain{4.6} & \textbf{31.6}\padgain{3.6} & \textbf{77.7}\padgain{0.6}
& \textbf{95.6}\padgain{0.3} & \textbf{91.5}\padgain{1.6} & \textbf{24.8}\padgain{3.6} & \textbf{33.7}\padgain{3.1} & \textbf{79.2}\padgain{1.1} \\
\hline\hline
\end{tabular}%
}
\vspace{-2mm}
\end{table*}

\textbf{Few-shot data protocol.}
We randomly choose $N\in\{1,2,4\}$ set of multi-view samples per category for the few-shot data setting. Note that for M2AD dataset~\cite{m2ad}, these $N$ normal instances are selected from different illumination conditions.

\textbf{Training and inference.}
We train RD++ for 300 epochs, MambaAD for 1,000 epochs, INP-Former for 200 epochs and Dinomaly2 for 40,000 iterations. Both the original backbones and their CNS-Adapter variants share the same setting. In our two-stage training strategy, we set the first quarter of training stages as within-view training, where the self-augmented references are generated by rotations within $\pm30^\circ$ and elastic deformation of the query. The remaining cross-view training uses the selected cross-view references. The ratio of synthetic anomalies and normal samples is set to 1:1 for both stages.

\subsection{Pose-agnostic AD Task}

\textbf{Generative backbones.}
For pose-agnostic AD, we use FLUX.2-klein-4B~\cite{flux2kleinbase4b} and Stable Diffusion 2.1-base~\cite{sd2.1} that of different generative architectures for the same image-level reconstruction as existing methods. Adapters are inserted into every attention layer of the FLUX transformer and every self-attention layer of the SD U-Net. The references are encoded and passed through the frozen backbone at timestep $t=0$, caching the reference tokens at each adapted layer in advance. At each denoising step, the adapter matches the current query tokens against the cached reference tokens from the same layer to guide reconstruction. Following ~\cite{mv-adapter}, all pretrained weights within the backbone remain frozen, while only inserted adapters are trained. This preserves the pretrained image priors and limits the additional training cost of adapting these large models. The adapters are optimized with a flow-matching objective in FLUX and a noise-prediction MSE loss in SD. Images are processed at $512\times512$ with the prompt \emph{"a normal \{category\}, \{$*$\} photo"}, where \emph{\{category\}} denotes the product category while \emph{\{$*$\}} denotes \emph{"toy figure"} for MAD\_sim~\cite{pad} and \emph{"industrial product"} for PIAD\_synt~\cite{piad}. For these generative backbones, the mid-stage reconstruction state $H_\ell$ denotes the image-token features output by the backbone's original attention module.

\textbf{Sparse-view data protocol.}
We evenly select 10\% or 20\% training samples from the pose-agnostic AD datasets. Samples in the original datasets and our sparse-view datasets are both arranged according to a uniformly changing inspection perspective.

\textbf{Training and inference.}
We train the two CNS-Adapter variants using AdamW with a learning rate of $5\times10^{-5}$, weight decay 0.01, 20 warm-up steps, a global batch size of 160, and bf16 precision. Within the total 250 training epochs, we set the first 50 as the within-view stage and the remaining 200 as the cross-view stage. During inference, the query is noised to strength 0.5 and denoised over the remaining 15 of 30 sampling steps with guidance scale 3.0. The final discrepancy comparison uses the features in PIAD detector~\cite{piad} together with DSAS. We omit synthetic anomaly strategy for generative backbones, since the training noisy latent plays the same role of disturbing the input features, encouraging the model to draw on the references to recover the normal patterns.

\subsection{Reference and Hyperparameter}
\textbf{Reference selection.}
References in our CNS-Adapter are selected from available training samples in different data-scarce protocols, and they are fixed for each category during training and inference. For MAD\_sim, and PIAD\_synt datasets, we evenly select five references while excluding them from the training set. Since their available training samples are ordered by uniformly variant viewpoints, our selected references evenly cover the angular range of the training views.
For M2AD, we choose references from azimuths of $0^\circ$ / $60^\circ$ / $150^\circ$ / $210^\circ$ / $300^\circ$, which are evenly sampled from available illumination settings. It is worth noting that the Real-IAD dataset consists of only five fixed viewpoints per instance without illumination changes. References and queries from the same viewpoint are highly similar across instances, which can lead the model to rely on identical copy rather than matching across viewpoints. Thus in Real-IAD, we instead use four references that exclude the view of query. We also share the same reference group across three few-shot settings in Real-IAD and keep them as training targets.

\textbf{Hyperparameter setting.}
The reported pose-agnostic AD configuration on MAD\_sim and PIAD\_synt uses $\lambda=2$; the multi-view AD configuration on Real-IAD and M2AD uses $\lambda=1$. The DSAS requires at least $m=6$ locally consistent matches in both tasks. Table~\ref{tab:component_ablation} and Table~\ref{tab:hparam_ablation} analyze these choices.

\section{Additional Ablation Study}
\label{sec:more ablation studies}
We conduct more ablation study as shown in Table~\ref{tab:component_ablation} and Table~\ref{tab:hparam_ablation}, isolating the roles of more detailed components in our CNS-Adapter. 

\textbf{Mutual correspondence check.}
As shown in Table ~\ref{tab:component_ablation}, removing the mutual check (w/o $\mathcal{K}_i$) weakens the detection performance in both datasets. A reference patch resembles a query patch but may yet match a different part of the object in the reverse direction. The mutual check accepts a reference view for query location $i$ only if the reverse match returns to a neighborhood of $i$. This ensures the established CNS associations with more strict spatial agreement across views, rather than relying on naive one-way appearance similarity alone.

\textbf{Local and global reference attention.}
As shown in Table~\ref{tab:component_ablation}, both attention branches contribute a lot to the detection performance, indicating the CNS guidance for reference evidence retrieving. However, their specific impacts vary on different datasets. MAD\_sim benefits more from global reference attention ($C_{\text{glb}}$), whereas Real-IAD is more sensitive to local reference attention ($C_{\text{loc}}$). For MAD\_sim dataset, large pose changes can make a local match imprecise. Global attention can still retrieve relevant evidence elsewhere in the reference views. For Real-IAD dataset, however, the repeatable camera viewpoints make matched neighborhoods more informative about fine details such as edges and textures. Combining the two branches enables the adapter to benefit from both broad visual context and fine local evidence.

\textbf{Correspondence bias.}
As shown in Table~\ref{tab:component_ablation}, adding the correspondence bias $B$ generally improves the performance on the two datasets. The bias assigns higher attention scores to neighborhoods with stronger query-reference correspondences while keeping all reference tokens accessible. Local correspondences can thus guide the global read even when normal evidence extends beyond the matched neighborhood.

\textbf{Selective query retention.}
Without the selection weight (w/o $\gamma$), the identity anchor will degrade into ordinary self-attention as formulated in Main Eq.~\ref{eq:identity_anchor}, weakening detection performance in both datasets in Table~\ref{tab:component_ablation}. The selection weight $\gamma$ is the application of bidirectional CNS guidance in identity anchors, leading the selective retention of normal evidence within queries. Specifically, $\gamma$ controls how much each neighboring query token contributes to the normal reconstruction. This allows the anchor to preserve query-specific details consistent with normal cross-view variation, while reducing the risk of copying anomaly content into the reconstruction.

\textbf{Normal calibration.}
Normal calibration statistics $q_{95}$ and $q_{50}$ further improve the overall performance on both datasets, as illustrated in Table~\ref{tab:component_ablation}. Since normal patches can differ across views, we calibrate query-reference match distances separately for each category. As denoted in Main Eq~\ref{eq:normal_support}, the adapter gives full weight to query features at distances up to $q_{95}$, then reduces their weight at a rate set by $q_{95}-q_{50}$. This preserves local detail under typical viewpoint variation and limits reliance on query features when reference support is unusually weak.

\textbf{Reference candidate selection.}
DSAS extends the CNS correspondences from feature reconstruction to anomaly scoring. A reference region can lower the anomaly score only when enough neighboring matches agree on its displacement. Table~\ref{tab:hparam_ablation} shows that a smaller positive support threshold works well on both datasets. With no filtering ($m=0$), an isolated match can make an anomalous patch appear normal, which may explain the slight drop in performance. An overly strict threshold can reject valid matches near object boundaries or view-induced changes, leading to decreased performance. In these regions, DSAS loses reference evidence that could otherwise correct a high reconstruction error.

\textbf{Reference scoring weight.}
Table~\ref{tab:hparam_ablation} reflects that the influence of different reference scoring weights also varies in different settings. As illustrated in Main Eq~\ref{eq:dual_sources}, DSAS takes the smaller of the two-source discrepancies, a larger $\lambda$ makes the reference evidence more selective. MAD\_sim benefits from this more strict selection due to its wider geometric variation between references and queries. For Real-IAD, the fixed view configurations make local correspondences more repeatable, and a moderate weight already allows reliable matches to correct reconstruction errors.

\textbf{Synthetic anomaly training.}
As illustrated in Table~\ref{tab:synthetic_anomaly}, the benefit of synthetic anomaly training depends on the reconstruction backbone. For vision backbones, synthetic defects encourage the model to identify and correct abnormal content using reference evidence, extending reconstruction beyond learning intrinsic normal patterns from clean observations. For generative backbones, the mid-stage original latents are already perturbed with noise, and additional synthetic anomalies will instead decrease the performance. Moreover, such synthetic augmentation may not produce the same improvement on standalone backbones as our CNS-Adapter variants, demonstrating the effectiveness of our method to some extent.

\section{Reference Scheme Analysis}
\label{sec:more reference settings}

Cross-view Normal Support depends on which references are available and how the adapter learns to use them. We separately examine the influence of reference count, reference selection, viewpoint gap and training strategy while retaining the stated data budgets.

\textbf{Reference count.}
Table~\ref{tab:reference_number} complements Main Fig.~\ref{fig:reference number}, showing a trade-off between viewpoint coverage and the number of training targets. Too few references can leave some object surfaces poorly represented, making reliable matches harder to find. As their coverage improves, the additional references offer less distinctive visual information and reduce the training target. A larger reference set also increases the computation burden for query-reference matching. We validate that five references strike a practical balance across the two datasets, while both fewer and larger reference sets will degrade the detection performance partly.

\textbf{Reference selection.}
As shown in Table~\ref{tab:reference_setting}, our default strategy with evenly selected references performs consistently well across different datasets. Although not achieving the best overall performance in certain scenarios, it is more commonly adapted to multiple inspection settings compared to random or neighboring references. Spacing references across the available viewing range exposes more comprehensive normal evidence and reduces the occasional dependence on specific observations. This makes uniform reference selection a practical default across different viewing settings.

\textbf{Viewpoint gap.}
The main Fig.~\ref{fig:viewgap} illustrates the impact of different viewpoint gaps on detection performance, where $\Delta_{\text{view}}$ measures the angle between each query and its nearest reference. Based on the well-trained checkpoints under our default evenly selected references, we adjust the reference views according to different queries during inference to establish the viewpoint gap. On M2AD dataset, a query reads five references under consecutive azimuths starting $\Delta_{\text{view}}$ away from its own. On MAD\_sim dataset, we estimate the query poses with VGGT~\cite{vggt} and select the nearest reference within gap bin $\Delta_{\text{view}}$, the other four are added by farthest point sampling over viewing directions. The increasing view gap has a relatively modest impact on M2AD, which consists of fixed inspection viewpoints. For MAD\_sim, however, the viewpoint variation is larger and detection performance declines markedly despite a nearly unchanged proportion of matched query tokens, which reveals the reduction of the useful normal content under larger view gaps. The ability to accommodate these reference changes without retraining supports the effectiveness of dynamic CNS establishment compared with dependence on the fixed reference configuration. Moreover, the performance decline at larger view gaps highlights the importance of evenly distributed references for robust detection.

\textbf{Training strategy.}
Our two training stages play complementary roles in CNS-style cross-view learning, as presented in Table~\ref{tab:reference_setting}. The starting within-view reference training with self-augmented queries learns the geometric invariance and robust features. It lays foundation for the more complex cross-view training with selected references, which plays the main part of our training scheme. The combined strategy gives the strongest overall results on M2AD and remains competitive on MAD\_sim.

\vspace{-3mm}
\section{Additional Quantitative Results}
\label{sec:more experimental results}

Table~\ref{tab:poseagnosticad_more}, Table~\ref{tab:realiad_more} and Table \ref{tab:m2ad_more} extend the main comparisons with additional AP and maximum F1 scores (F1), which further demonstrate the effectiveness of our CNS-Adapter. We relate these results to the differences between backbone representations and inspection conditions.

\textbf{Pose-agnostic AD results.}
As shown in Table~\ref{tab:poseagnosticad_more}, on MAD\_sim and PIAD\_synt datasets, FLUX.2-klein with CNS-Adapter achieves the SOTA pixel-level AP/F1, and image-level F1 in all four sparse-view settings. Averaged across these settings, our gains over the best reported 3D-based result for each metric are \textcolor{purple}{9.1$\uparrow$}/\textcolor{purple}{9.9$\uparrow$}/\textcolor{purple}{0.8$\uparrow$}, respectively. Both SD2.1 and FLUX.2-klein improve on all three metrics with CNS-Adapter, with average gains of \textcolor{purple}{10.4$\uparrow$}/\textcolor{purple}{11.6$\uparrow$}/\textcolor{purple}{0.7$\uparrow$} over their respective backbones.

\textbf{Multi-view AD results.}
The additional results for multi-view AD are shown in Table~\ref{tab:realiad_more} and Table~\ref{tab:m2ad_more}. On Real-IAD dataset, our CNS-Adapter variants achieve the SOTA results on object-level AP/F1 and image-level F1 in every few-shot setting. We improve these metrics for all four backbones with average gains of \textcolor{purple}{2.1$\uparrow$}/\textcolor{purple}{0.8$\uparrow$}/\textcolor{purple}{2.0$\uparrow$}, respectively. For pixel-level AP/F1 performance, we also achieve a consistent improvement for RD++ and MambaAD backbones. There are slight declines for INP-Former under 2- and 4-shot settings and for Dinomaly2 on these pixel-level metrics. We validate that both the two ViT-based backbones already achieve precise detection on Real-IAD, where the inspection scenario is relatively simple and fixed. Our training strategy with synthetic anomalies shifts their reconstruction patterns toward restoring normal appearance in corrupted regions, which may induce a small cost to pixel-level precision. However, for the more challenging M2AD dataset, where both viewpoint and illumination vary, we attain the best reported results on all five metrics at every few-shot settings, as shown in Table~\ref{tab:m2ad_more}. The averaged improvements in O-AP, O-F1, P-AP, P-F1, and I-F1 achieve \textcolor{purple}{2.6$\uparrow$}/\textcolor{purple}{1.1$\uparrow$}/\textcolor{purple}{2.9$\uparrow$}/\textcolor{purple}{3.6$\uparrow$}/\textcolor{purple}{0.6$\uparrow$}, respectively.

Together, these results further demonstrate the effectiveness of our proposed CNS in guiding the normal reconstruction, while also revealing the influence of different inspection settings.

\section{Additional Qualitative Results}
\label{sec:more visualization results}

\begin{figure*}[t]
  \centering
  \includegraphics[width=0.9\linewidth]{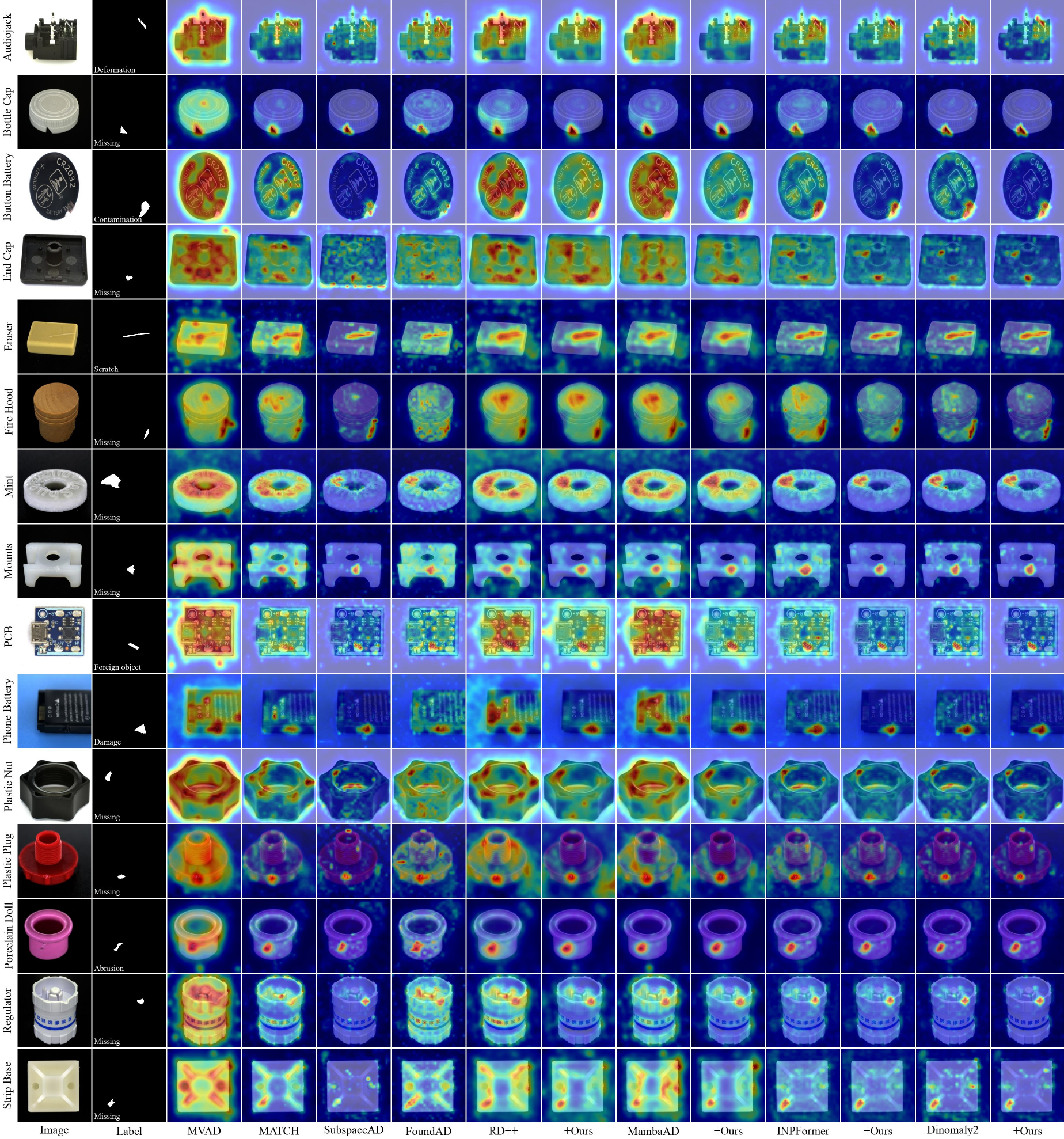}
    \caption{\textbf{Additional qualitative results of anomaly localization} on Real-IAD dataset ~\cite{realiad} (first 15 categories) under 2-shot setting.}
    \label{fig:realiad_a}
\end{figure*}

\begin{figure*}[t]
  \centering
  \includegraphics[width=0.9\linewidth]{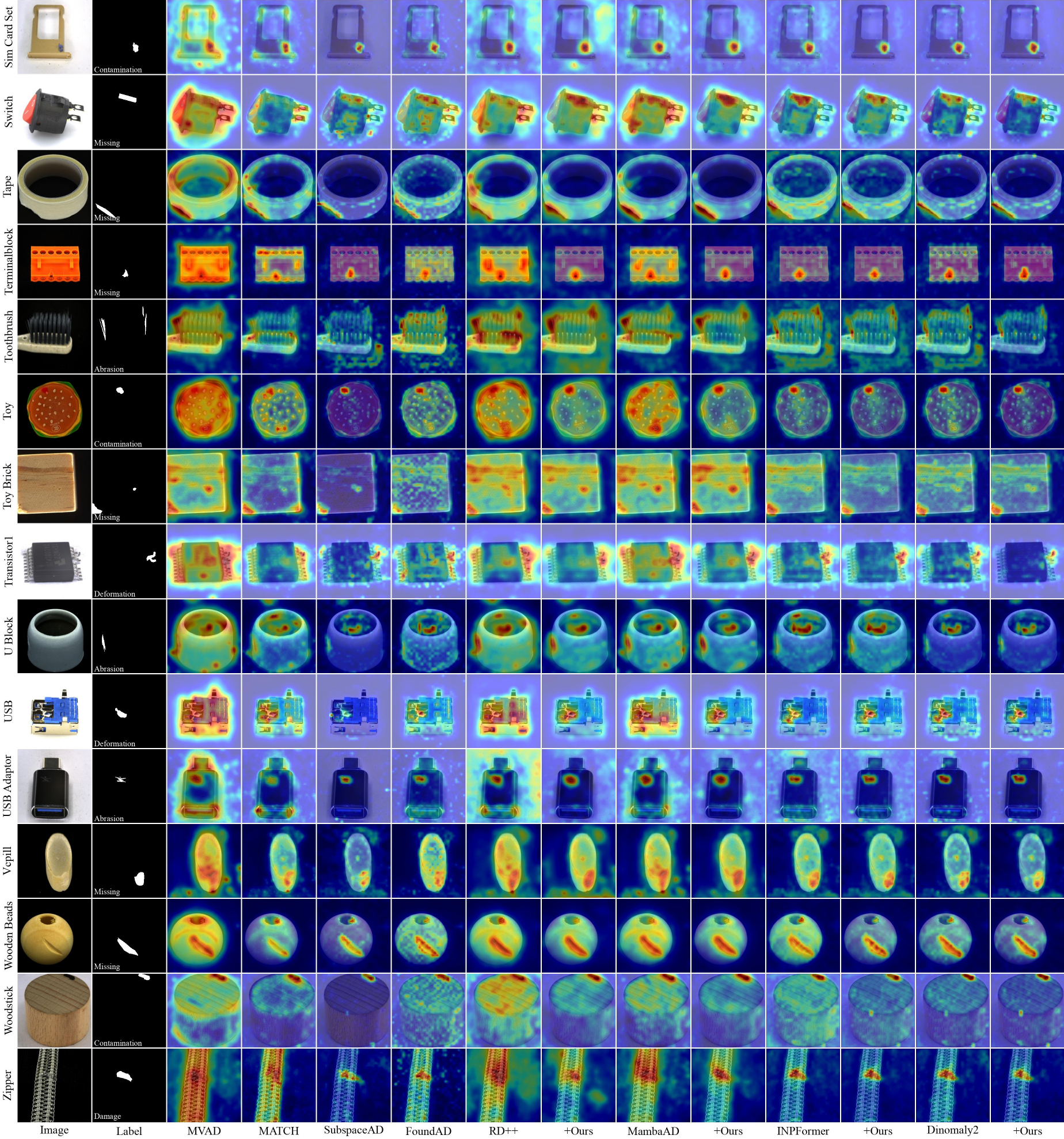}
    \caption{\textbf{Additional qualitative results of anomaly localization} on Real-IAD dataset ~\cite{realiad} (last 15 categories) under 2-shot setting.}
    \label{fig:realiad_b}
\end{figure*}

\begin{figure*}[t]
  \centering
  \includegraphics[width=0.9\linewidth]{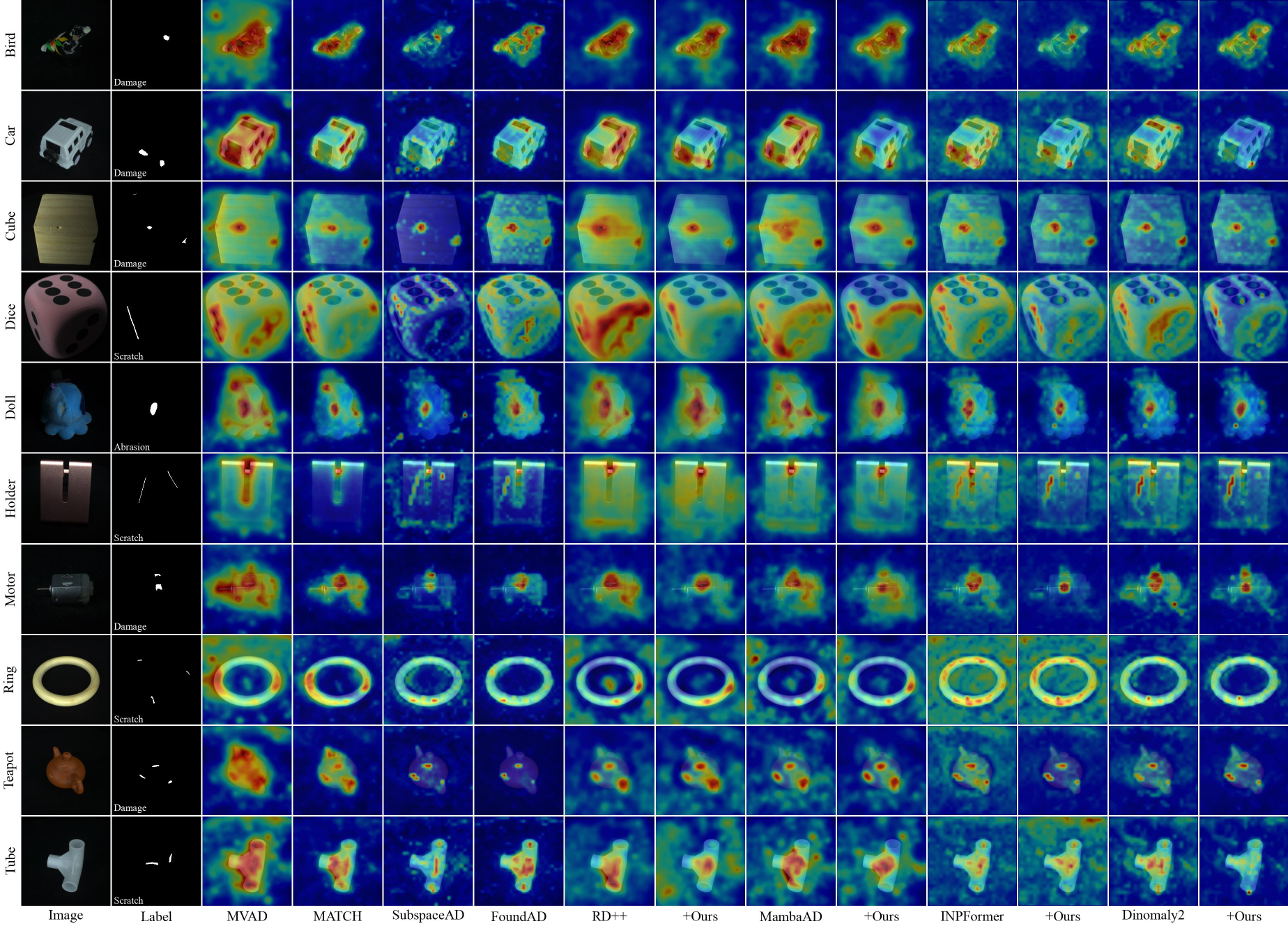}
    \caption{\textbf{Additional qualitative results of anomaly localization} on M2AD ~\cite{m2ad} dataset under 2-shot setting.}
    \label{fig:m2ad_all}
\end{figure*}

Fig. \ref{fig:realiad_a}, Fig.~\ref{fig:realiad_b} and Fig.~\ref{fig:m2ad_all} compare the anomaly maps before and after integrating CNS-Adapter across product categories, defects, and observation conditions. These qualitative results intuitively illustrate four improvements by our CNS-Adapter over the standalone backbones: (i) \emph{more complete and coherent responses}, with fewer gaps along elongated defects such as scratches; (ii) \emph{clearer anomaly boundaries}, as the sharper contrast between anomalous regions and adjacent normal surfaces makes the defect contours easier to discern; (iii) \emph{fewer false positives on normal regions}, as spurious responses to view-induced changes in the appearance of intact surfaces and contours are better suppressed; and (iv) \emph{more sensitive to subtle anomalies}, whose weak responses are more readily distinguished from their surroundings, particularly under low illumination settings.

\begin{table}[t]
\centering
\caption{\textbf{Comparison of computational efficiency}. Represented in the form of baseline / + Ours.}
\label{tab:efficiency}
\resizebox{\columnwidth}{!}{%
\begin{tabular}{l|c|c|c}
\hline
Backbone & \#Params & Mem. (GB) & Inf. (s/image) \\
\hline
RD++~\cite{rd++}       & 176.6M / +3.2M   & 1.01 / +3.53 & 0.01 / +0.16 \\
MambaAD~\cite{mambaad}      & 25.7M / +1.7M    & 0.68 / +2.06 & 0.01 / +0.04 \\
INP-Former~\cite{inpformer}   & 155.1M / +18.9M  & 1.31 / +0.75 & 0.01 / +0.02 \\
Dinomaly2~\cite{dinomaly2}    & 146.6M / +18.9M  & 1.44 / +0.58 & 0.01 / +0.02 \\
\hline
SD2.1~\cite{sd2.1}        & 968.9M / +185.7M & 2.45 / +0.69 & 1.30 / +2.87 \\
FLUX.2-klein~\cite{flux2kleinbase4b} & 4.0B / +715.7M   & 8.08 / +9.52 & 3.89 / +2.58 \\
\hline
\end{tabular}%
}
\vspace{-2mm}
\end{table}

\section{Computational Efficiency}
\label{sec:efficiency comparisons}

Table ~\ref{tab:efficiency} presents a comparative analysis of computational efficiency across multiple baselines with and without our method, reporting parameter count, memory consumption, and per-image inference latency on the same device. All measurements exclude reference feature extraction. These results demonstrate that our plug-in introduces only reasonable memory overhead and modest computational cost. Notably, the increase in parameter count is minimal, and the additional memory consumption along with inference latency remains acceptable, which vary in different baselines. The ViT-based backbones ~\cite{inpformer,dinomaly2} perform query-reference matching on a fixed $28\times28$ patch grid throughout decoding. By contrast, MambaAD ~\cite{mambaad} and RD++ ~\cite{rd++} use multi-scale decoders whose finest stage operates at a higher resolution $64\times64$, inevitably increasing the computational cost. This issue is particularly prominent for RD++ with more high resolution stages. For the generative backbones SD2.1 and FLUX.2-klein, the relevant cost is also higher. Besides the fact that they are designed for general-purpose image generation rather than efficient detection, our implementation that applies CNS conditioning at every mid-stage layers also accumulates the cost throughout reconstruction. A promising direction is thus to explore more efficient reconstruction-based AD architectures and to CNS guidance application to better balance the detection performance and computational cost.

\begin{figure*}[t]
  \centering
  \includegraphics[width=0.9\linewidth]{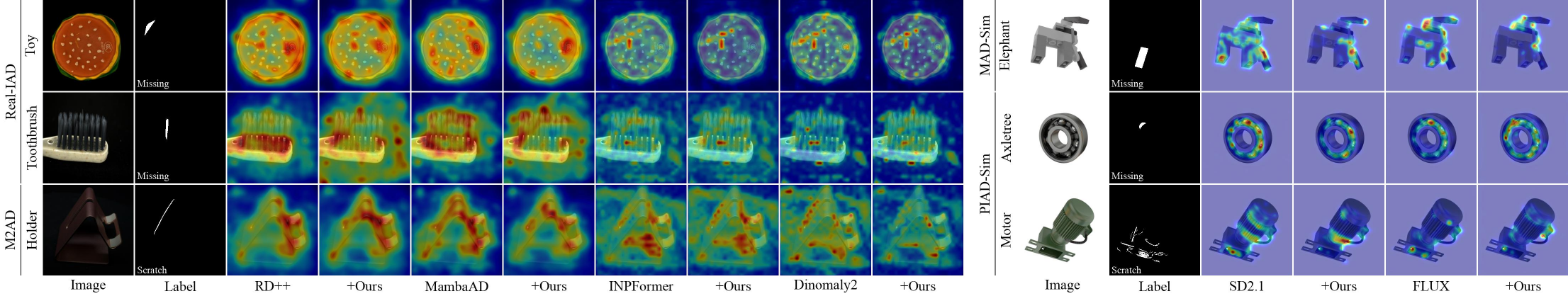}
    \caption{\textbf{Failure cases in detection} on four datasets under 1-shot (for~\cite{realiad,m2ad}) or 10\% sparse-view (for~\cite{pad,piad}) setting.}
    \label{fig:failure}
\end{figure*}

\section{Limitations and Failure Cases}
\label{sec:failure case analysis}

Fig.~\ref{fig:failure} illustrates several limitations of our proposed method, revealing three failure cases in detection: (i) \emph{missing components} in Toy and Elephant fail to be restored, since the associations are based on visible content rather than the exposed background part; (ii) \emph{repeated structures} in Toothbrush and Axletree may result in ambiguous local correspondences, making it difficult to distinguish genuine anomalies from these visually similar elements; and (iii) \emph{narrow scratches} in Holder and Motor occupy only a fraction of a feature patch, so their weak responses can be mistakenly suppressed by our complementary reference-source anomaly scoring. These cases suggest that missing and repeated parts require stronger reasoning about the expected arrangement of components, whereas thin scratches call for finer spatial features.

\end{document}